\documentclass[11pt]{article}

\usepackage[final]{acl}
\usepackage{times}
\usepackage{latexsym}
\usepackage{enumitem}
\usepackage[T1]{fontenc}
\usepackage[utf8]{inputenc}
\usepackage[arabic,farsi,english]{babel}
\usepackage{microtype}
\usepackage{multirow}
\usepackage{ragged2e}
\usepackage{inconsolata}
\usepackage{graphicx}
\usepackage{amsmath}
\usepackage{amssymb}
\providecommand{\translit}[1]{{\scriptsize\itshape #1}}
\DeclareUnicodeCharacter{02BF}{\textquoteleft}
\providecommand{\tablebullet}[1]{\noindent\textbullet~#1\par}
\usepackage{booktabs}
\usepackage{makecell}
\usepackage{xcolor}
\usepackage[most]{tcolorbox}
\usepackage{capt-of}
\usepackage{array}
\usepackage{tabularx}

\newenvironment{poemblock}[1]{%
    \par\vspace{3pt}
    {\centering\bfseries #1\par}
    \vspace{2pt}
}{%
    \par\vspace{2pt}
}

\newcommand{\poemcouplet}[2]{%
    \noindent
    \parbox[t]{0.48\linewidth}{%
        \centering
        \FR{#2}%
    }%
    \hfill
    \parbox[t]{0.48\linewidth}{%
        \centering
        \FR{#1}%
    }%
    \par\vspace{1pt}
}

\newcommand{\poemline}[1]{%
    \noindent
    \parbox[t]{\linewidth}{%
        \raggedleft
        \FR{#1}%
    }%
    \par\vspace{1pt}
}

\newcommand{\poemseparator}{%
    \par\vspace{4pt}
    \noindent\rule{\linewidth}{0.35pt}
    \par\vspace{4pt}
}

\definecolor{PromptBlue}{RGB}{0,0,145}
\definecolor{PromptGold}{RGB}{190,145,55}
\definecolor{PromptGray}{RGB}{132,132,132}
\definecolor{PromptGreen}{RGB}{119,172,116}
\definecolor{PromptLightGreen}{RGB}{246,252,246}
\definecolor{PromptLightGray}{RGB}{248,248,248}

\newcommand{\mSD}[2]{\makebox[1.8em][r]{#1}\,\makebox[3.0em][r]{(#2)}}
\newcommand{\mSDb}[2]{\textbf{\mSD{#1}{#2}}}
\newcommand{\mSDu}[2]{\underline{\mSD{#1}{#2}}}

\newcommand{\promptplaceholder}[1]{\texttt{\{#1\}}}
\newcommand{\promptsectionhead}[1]{%
  \par\medskip
  {\bfseries\color{PromptBlue}#1}%
  \par\smallskip
}

\newlist{promptitemize}{itemize}{1}
\setlist[promptitemize]{
  label=\textbullet,
  leftmargin=1.25em,
  itemsep=1.5pt,
  topsep=2pt,
  parsep=0pt,
  partopsep=0pt
}

\newenvironment{promptenumerate}
  {\begin{enumerate}[
      label=\textbf{\arabic*:},
      leftmargin=*,
      itemsep=1pt,
      topsep=2pt,
      parsep=0pt
    ]}
  {\end{enumerate}}

\tcbset{
  promptframe/.style={
    enhanced,
    breakable,
    fontupper=\small,
    colback=white,
    colframe=black!60,
    boxrule=0.8pt,
    arc=2mm,
    left=5mm,
    right=5mm,
    top=4mm,
    bottom=4mm,
    before skip=5mm,
    after skip=3mm
  },
  promptgrayblock/.style={
    enhanced,
    breakable,
    colback=PromptLightGray,
    colframe=PromptGold,
    boxrule=0.7pt,
    arc=1.5mm,
    fonttitle=\bfseries,
    coltitle=white,
    colbacktitle=PromptGray,
    left=3mm,
    right=3mm,
    top=2mm,
    bottom=2mm
  },
  promptgreenblock/.style={
    enhanced,
    breakable,
    colback=PromptLightGreen,
    colframe=PromptGreen,
    boxrule=0.7pt,
    arc=1.5mm,
    fonttitle=\bfseries,
    coltitle=white,
    colbacktitle=PromptGreen,
    left=3mm,
    right=3mm,
    top=2mm,
    bottom=2mm
  }
}
\title{Beyond Meter: Benchmarking Formal Compliance, Lexical Diversity, and Aesthetic Quality in Persian Poetry Generation}

\author{
  \textbf{Melika Nobakhtian\textsuperscript{1}},
  \textbf{Erfan Ahmadi\textsuperscript{2}},
  \textbf{Golboo Rashidi\textsuperscript{2}}
\\
  \textbf{Mohammad Taher Pilehvar\textsuperscript{3}},
  \textbf{Yadollah Yaghoobzadeh\textsuperscript{2,1}}
\\
  \textsuperscript{1}Tehran Institute for Advanced Studies, Khatam University, Iran
\\
  \textsuperscript{2}School of Electrical and Computer Engineering, University of Tehran, Iran
\\
  \textsuperscript{3}School of Computational and Mathematical Sciences, Cardiff University, UK
\\
  \small\texttt{m.noubakhtian@teias.institute},
  \small\texttt{erfan.ahmadi@ut.ac.ir},
  \small\texttt{golboorashidi@ut.ac.ir},
\\
  \small\texttt{pilehvarmt@cardiff.ac.uk},
  \small\texttt{y.yaghoobzadeh@ut.ac.ir}
}

\begin{document}
\maketitle
\begin{abstract}
Large language models (LLMs) now write poetry in many forms, but it is unclear how close their poems come to human-written poetry and which evaluations can tell. Classical Persian poetry makes this testable: every form follows a quantitative meter (\emph{aruz}) that can be recognized automatically, whereas qualities such as freshness can only be judged by readers. We build a controlled evaluation of 2,560 poems from four LLMs across eight forms and five prompting strategies. We compare them with 1,024 classical poems on form, lexical diversity, corpus novelty, semantic similarity, and predictability, and collect ratings from human readers and an LLM judge. The gap to human poetry grows as measures move from surface-level rules to deeper qualities such as compositional surprise, and standard automated metrics may miss that gap. 
Generated poems introduce wording absent from the classical corpus almost as often as human poems do, yet they are far more predictable in every form, and readers rate freshness as their weakest quality. The LLM judge agrees with readers on freshness, cohesion, and naturalness, but not on overall quality, emotion, or music. We release the poems, ratings, and code.\footnote{\url{https://github.com/MelikaNobakhtian/persian-poetry-llm}}
\end{abstract}

\section{Introduction}
\label{sec:intro}

Large language models (LLMs) now write poetry, and their output is evaluated with automatic metrics and, increasingly, with LLM judges. We still do not know how close these poems come to human-written poetry, or what each measure can see. Classical Persian poetry is a useful test case. Every classical form is composed in a quantitative meter, \textit{aruz}, which specifies a sequence of long and short syllables for each hemistich and can be recognized automatically at scale with a trained classifier \citep{SHAHRESTANI2025103222}. Form is therefore a well-defined constraint that can be scored automatically, whereas other qualities, such as imagery and freshness, are harder to capture automatically and need readers.

Most constrained-poetry work changes the model or its decoding through control tokens, constrained decoding, or fine-tuning \citep{amina-etal-2025-form,jagadeeshan2026chandomitra,panahandeh2023tppoettransformerbasedpersianpoem}. We keep both fixed and change only the prompt. PoeTone \citep{qu2026poetone} compares prompting strategies for Chinese Songci, and existing Persian work addresses prosody recognition, rhyme detection, retrieval, or unconstrained literary generation \citep{SHAHRESTANI2025103222,rezaei2026chaame,kalhor2026ghazalbench,tourajmehr-etal-2025-evaluating}. There is no controlled study of this kind for Persian.

We ask three questions. \textbf{Q1:} Should form be given to a model as rules or as an example? \textbf{Q2:} Where do generated poems stand against human poems, measure by measure? \textbf{Q3:} Can an LLM judge stand in for human readers, and on which qualities?

We cross eight forms, five prompting strategies, and four instruction-tuned models in a balanced set of $2{,}560$ poems. Each request controls form, theme, length, and, where applicable, meter. We score meter accuracy with a prosody classifier, together with lexical diversity, novelty against the classical corpus, semantic similarity, and perplexity, and we compare these with $1{,}024$ classical poems of the same forms. Human readers and an LLM judge rate a subset of poems on the same Persian-critical aesthetic rubric. The fixed grid, prompts, and evaluation protocol constitute a controlled generative benchmark: a new model is evaluated by generating under the same conditions and applying the same protocol, as in other open-ended generation benchmarks \citep{jiang2026artificial,zhao2026cciv}. The $2{,}560$ poems are its instantiation for four models.

For Q1, an example conveys form better than its rules. A complete symbolic meter specification performs like merely naming the meter, while one human example raises accuracy substantially. For Q2, the gap to human poetry grows as measures move from surface-level rules to deeper qualities such as compositional surprise. The strongest conditions come close to classical verse in meter. Generated poems are somewhat less varied in vocabulary than classical poems, but they introduce wording absent from the classical corpus almost as often. Yet they are far more predictable in every form, and readers rate freshness as their weakest quality. Diversity and corpus novelty computed on generated text alone therefore miss the main difference. For Q3, the judge agrees with readers on freshness, cohesion, and naturalness, but not on overall quality, emotion, or music. 

\begin{figure*}[t]
\centering
\includegraphics[width=0.95\textwidth]{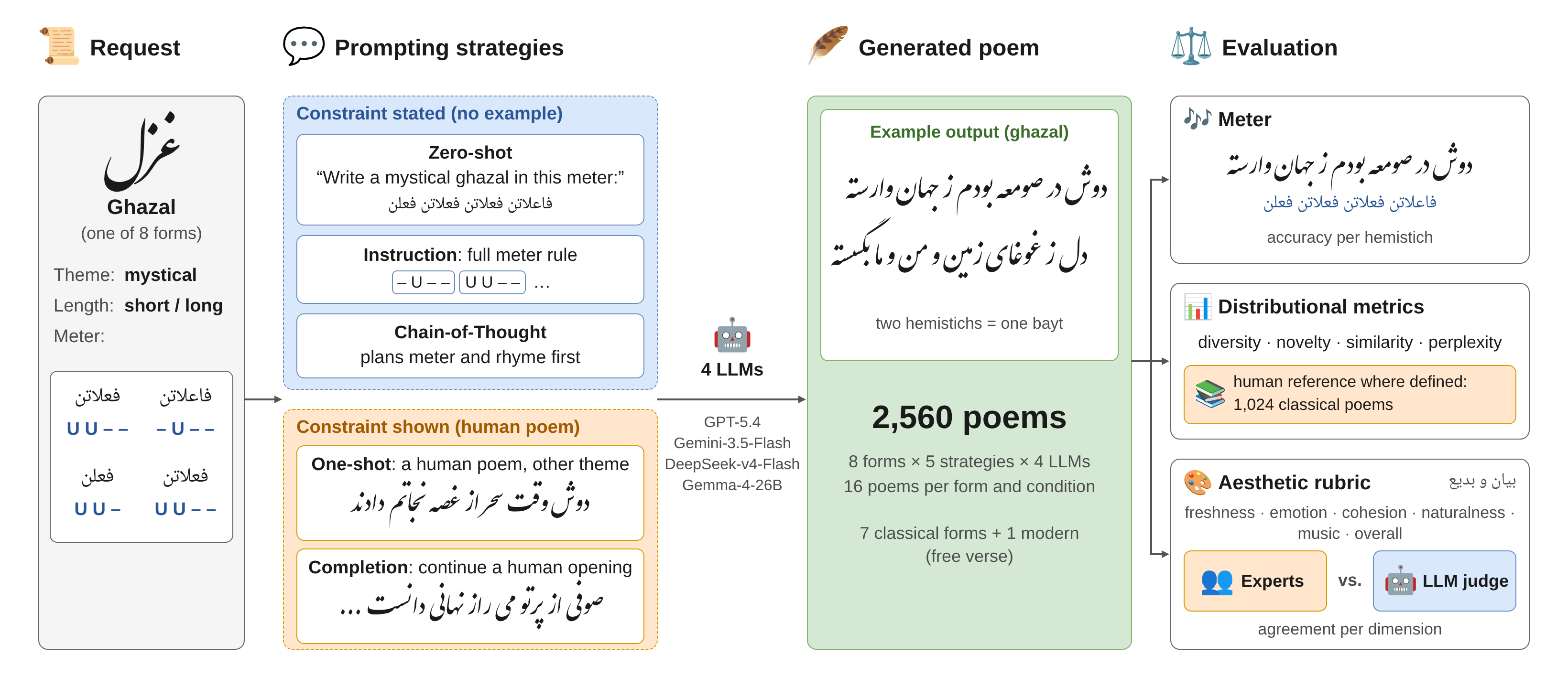}
\caption{Overview of our framework. Five prompting strategies convey
poem-form knowledge to models, whose outputs are assessed
via automatic metrics, an LLM judge, and human evaluation under a fixed
generation and evaluation protocol.}
\label{fig:framework}
\end{figure*}

\paragraph{Contributions.}
(i) A controlled generative benchmark for Persian poetry: a fixed grid of eight forms and five prompting strategies with automatic meter scoring and a human reference, instantiated with $2{,}560$ poems from four models.
(ii) Evidence that examples convey form better than rules.
(iii) A comparison with classical poems showing that the gap grows from form and vocabulary to predictability and freshness.
(iv) A Persian-critical aesthetic rubric applied to readers and an LLM judge, showing where the judge can and cannot replace readers.

\section{Related Work}
\label{sec:related}

\paragraph{Constrained poetry generation.}
Prior work has enforced poetic form through training or decoding interventions. Deep-speare \citep{lau-etal-2018-deep} jointly models language, meter, and rhyme for English sonnets, and \citet{zugarini2021generate} revise generated poems with reinforcement learning; \citet{liang2024controllable} survey such control methods for LLMs. \citet{jagadeeshan2026chandomitra} use constrained decoding to generate metrical Sanskrit verse, while \citet{amina-etal-2025-form} incorporate rhyme, meter, and line-boundary controls into Bangla pretraining and candidate selection. For English and German sonnet translation, \citet{klumpp-2026-quantitative-analysis} find that prompting for form improves meter and rhyme at some cost to meaning. These studies show what systems can achieve when generation is explicitly constrained. We instead hold the model and decoding procedure fixed and vary only the prompt, testing how effectively different representations of a formal constraint elicit knowledge already available to the model.

\paragraph{Prompting formal constraints.}
Closest to our work is PoeTone \citep{qu2026poetone}, which evaluates $18$ models on Chinese Songci using the same five prompting strategies and a rule-based conformity metric. CCiV \citep{zhao2026cciv} evaluates $17$ models on Chinese Ci poetry with a direct prompt and a prompt that supplies the full structural and tonal template; it has no exemplar condition, no human evaluation, and no human-poetry reference. The formal constraint differs typologically. Ci and Songci use character-count and tonal templates, whereas Persian \textit{Aruz} specifies sequences of long and short syllables that must be inferred from unvocalized orthography. Because Persian syllabification depends on context, elision, and poetic license \citep{SHAHRESTANI2025103222}, we recognize meter with a trained classifier rather than a lookup procedure. PoeTone reports strategy effects that vary across models and finds no reliable benefit from chain-of-thought. We likewise find chain-of-thought ineffective, but observe a consistent distinction across models and forms: strategies containing an exemplar outperform those conveying the constraint only verbally or symbolically.

\paragraph{Evaluating generated poetry.}
Because automatic metrics capture poetic quality poorly \citep{chen2024evaluatingdiversityautomaticpoetry}, recent evaluations combine computational measures, LLM judges, and human annotation. \citet{al-ghallabi-etal-2025-fann} use overlap, entailment, an LLM judge, and expert annotation for Arabic poetry understanding, while \citet{chen2025benchmarking} find GPT-4-based aesthetic metrics more aligned with human judgments than BLEU or COMET for classical Chinese poetry translation. Evidence for replacing human readers with LLM judges remains mixed: \citet{sawicki2025largelanguagemodelsoutperform} report strong performance on poetry ranking, whereas \citet{wang2026can} find substantial disagreement with professional poets. \citet{marecek-etal-2025-evaluation} compute such measures on both human-written and generated Czech poems and find that semantic properties predict readers' overall impression better than meter or rhyme. We therefore administer the same rubric to an LLM judge and human annotators and examine agreement separately by dimension. For distributional evaluation, we follow \citet{zhang2024llmbasedmultiagentpoetrygeneration} in measuring distinct-$n$ and corpus-relative novelty-$n$, and \citet{jiang2026artificial} in using pairwise embedding similarity to identify homogeneous outputs. We additionally compare perplexity on generated and human poetry of the same forms, and treat predictability as distinct from lexical diversity and corpus novelty.

\paragraph{Persian poetry and NLP.}
Most Persian poetry research has addressed analysis, not controlled generation. Existing resources cover prosody recognition \citep{SHAHRESTANI2025103222}, rhyme and radif detection \citep{rezaei2026chaame}, literary comprehension \citep{ghahroodi2024khayyam}, and allusion understanding \citep{nobakhtian2025evaluating}. Generation studies translate prose into verse \citep{khanmohammadi2023prose2poem} or train models to generate classical couplets \citep{panahandeh2023tppoettransformerbasedpersianpoem}, but do not control and automatically score meter across poetic forms. \citet{tourajmehr-etal-2025-evaluating} evaluate Persian literary generation with an LLM judge validated against human ratings; we similarly validate the judge, but derive our rubric from the indigenous traditions of \textit{Bayan} and \textit{Badi'} and evaluate form-constrained composition. GhazalBench \citep{kalhor2026ghazalbench} finds that models can recover the meaning of canonical Hafez verses without reproducing their exact form. We study the complementary generation problem: composing new poems under jointly controlled form, theme, length, and meter. To our knowledge, no prior Persian evaluation combines these controls with automatic metrical scoring across multiple poetic forms.

\section{Methodology}
\label{sec:methodology}

We ask whether models follow a formal constraint from its symbolic specification or require an instance demonstrating it. Persian quantitative meter provides a clean test case because compliance is formally defined and can be scored automatically. We construct a balanced generation grid controlling form, theme, length, and meter, and vary only how the prompt conveys the constraint. We evaluate meter accuracy, lexical and semantic properties, predictability relative to human poetry, and aesthetic quality. Applying the same aesthetic rubric to human annotators and an LLM judge lets us assess the judge separately on each dimension.

\subsection{Controlled Generation Design}
\label{sec:benchmark}

\paragraph{Forms.}
We cover seven classical forms (Ghazal, Qasida, Masnavi, Qit'a, Ruba'i, Do-bayti, and Tak-bayt) and modern She'r-e now (free verse). They differ in length, rhyme, and admissible meters. She'r-e now has no quantitative meter and serves as a control. Table~\ref{tab:poetic-forms} in the appendix gives the form-specific constraints and themes.

\paragraph{Controlled generation grid.}
Each request specifies form, theme, length, and, where applicable, meter. We generate $16$ poems per form, varying the relevant lengths, meters, themes, or independent samples, for $128$ poems per model--strategy combination and $2{,}560$ poems overall. All model--strategy conditions use the same grid, balancing comparisons over form, theme, length, and meter. The full factorization appears in Table~\ref{tab:poetic-forms}.

\paragraph{Models and generation settings.}
We evaluate \texttt{gpt-5.4} \cite{singh2026openaigpt5card}, \texttt{gemini-3.5-flash}, \texttt{deepseek-v4-flash} \cite{xu2026deepseek}, and \texttt{gemma-4-26b-a4b-it} \cite{team2026gemma}. Prompts are in Persian and generations use temperature $1.0$. We sample once per grid entry, so that we measure each strategy's output distribution and not its best candidate. A fifth model, \texttt{claude-sonnet-5} \citep{anthropic2026sonnet5}, generates no poems and serves only as the aesthetic judge (Section~\ref{sec:aesthetic}).

\subsection{Prompting Strategies}
\label{sec:strategies}

We compare five strategies that hold the requested form, theme, meter, length, model, and decoding procedure fixed while varying how formal information is conveyed. Full Persian templates and English translations appear in Appendix~\ref{sec:appendix-prompts}.

\begin{description}
\setlength{\itemsep}{2pt}

\item[Zero-shot.] The task specification only.

\item[Instruction.] The task specification plus explicit rhyme and meter rules, including metrical feet, syllable-weight patterns, and syllable count per hemistich.

\item[Chain-of-Thought.] The model is asked to analyze the required meter, rhyme, structure, semantics, and rhetorical devices before composing. The analysis and poem are returned in separate fields, and only the poem is evaluated.

\item[One-shot.] The task specification plus one human-authored poem in the same form and meter but on a different theme. The exemplar is shared across models.

\item[Completion.] The model receives the opening of a human-authored poem matching the requested form, meter, and theme and is asked to continue it. The seed is one bayt, except for Tak-bayt and She'r-e now, for which it is one hemistich and one line, respectively.

\end{description}

\paragraph{Primary contrast.}
Instruction and One-shot retain the same task specification but convey formal information differently: the former states meter symbolically, whereas the latter demonstrates it through an instance. If the symbolic specification is sufficient, Instruction should match One-shot. If One-shot is higher, an exemplar conveys the meter better under these prompts. Completion also changes the task to continuation and supplies theme-matched content. Chain-of-Thought asks the model to state a plan before the poem; this plan does not reveal the model's internal reasoning.

\subsection{Evaluation Metrics}
\label{sec:metrics}

We evaluate poems on three axes: meter accuracy, lexical and semantic distribution, and aesthetic quality. A prosody classifier estimates how closely each poem follows the requested quantitative pattern. Distributional measures describe diversity, novelty against the classical corpus, semantic homogeneity, and predictability; we do not treat any of them as quality. Aesthetic quality is rated with a rubric grounded in the Persian critical tradition. Human annotators and an LLM judge apply the same rubric, so their agreement can be assessed on each dimension.
\subsubsection{Automatic Meter Recognition}
\label{sec:meter}

Quantitative meter specifies a target sequence of long and short syllables for each hemistich. Direct rule-based verification is impractical for Persian, however, because syllabification depends on context, elision, and poetic license \citep{SHAHRESTANI2025103222}. We use a trained classifier to recognize meter and score accuracy at scale.

\paragraph{Classifier.}
We adapt the ParsBERT-based classifier of \citet{SHAHRESTANI2025103222}, trained on $1.3$M Ganjoor-derived annotated couplets. We use the text-only variant instead of its marginally stronger G2P-augmented counterpart, so that scores do not depend on G2P quality for model-generated text. We extend the original eight-way task with an \textsc{Other} class covering meters outside our eight targets. This prevents an out-of-set line from being forced into a target class by a closed-set classifier.

\paragraph{Scoring.}
We split each generated poem into hemistichs and classify each hemistich independently. Meter accuracy is the proportion whose predicted meter matches the prompt's target meter:
\begin{equation}
\label{eq:meter}
\mathrm{MeterAcc} = \frac{1}{h}\sum_{h}
\mathbb{1}\!\left[\hat{m}(h) = m_{\mathrm{tgt}}(h)\right],
\end{equation}
where $\hat{m}(h)$ is the predicted meter and $m_{\mathrm{tgt}}(h)$ its requested meter. Free-verse poems are excluded. For Completion, we score only the model-generated continuation, not the human-authored seed; this reduces its accuracy from $88.3\%$ to $83.6\%$.

\paragraph{Validity.}
The classifier achieves $98.65\%$ accuracy and $98.51$ macro-$F_1$ on held-out data. It receives only an individual hemistich, never the prompt, strategy, or generating model, preventing direct condition leakage into scoring. This does not rule out differential error if prompting strategies produce text with systematically different linguistic properties; we address the resulting measurement risk in the limitations.

\begin{table*}[t]
\centering
\small
\setlength\tabcolsep{4pt}
\begin{tabular*}{\textwidth}{@{\extracolsep{\fill}} ll ccccc @{}}
\toprule
Model & Strategy & Meter$\uparrow$ & Dist-2$\uparrow$ & Nov-2$\uparrow$ & P-SS$\downarrow$ & PPL-Llama \\
\midrule
\multirow{5}{*}{GPT-5.4} & Zero-shot & \mSD{64.1}{33.3} & \mSD{89.2}{3.1} & \mSD{24.6}{7.8} & \mSD{74.7}{6.8} & \mSD{37.0}{14.9} \\
 & Instruction & \mSD{62.3}{29.4} & \mSD{88.5}{3.1} & \mSD{23.6}{8.7} & \mSD{75.5}{6.2} & \mSD{38.5}{19.0} \\
 & CoT & \mSD{48.6}{31.2} & \mSDu{90.7}{3.5} & \mSD{24.1}{8.3} & \mSD{75.6}{8.7} & \mSDu{40.7}{18.5} \\
 & One-shot$^\dagger$ & \mSDu{95.4}{3.5} & \mSDb{90.7}{3.0} & \mSDb{26.5}{9.1} & \mSDu{74.4}{7.7} & \mSDb{47.7}{27.4} \\
 & Completion$^\dagger$ & \mSDb{97.3}{2.0} & \mSD{89.7}{5.9} & \mSDu{25.1}{6.7} & \mSDb{70.3}{12.2} & \mSD{34.5}{13.2} \\
\midrule
\multirow{5}{*}{Gemini-3.5-Flash} & Zero-shot & \mSDu{97.5}{1.1} & \mSD{92.0}{2.9} & \mSDb{26.5}{8.7} & \mSD{70.7}{7.6} & \mSD{42.5}{23.5} \\
 & Instruction & \mSDb{97.9}{2.1} & \mSD{91.2}{3.0} & \mSD{22.8}{8.0} & \mSD{71.9}{8.0} & \mSDu{49.7}{41.8} \\
 & CoT & \mSD{96.5}{3.0} & \mSDb{93.0}{2.8} & \mSD{22.6}{8.4} & \mSDu{69.7}{6.3} & \mSD{48.9}{27.6} \\
 & One-shot$^\dagger$ & \mSD{97.2}{1.4} & \mSDu{92.2}{2.3} & \mSDu{24.9}{10.5} & \mSD{70.5}{8.6} & \mSDb{51.8}{36.1} \\
 & Completion$^\dagger$ & \mSD{95.8}{4.1} & \mSD{90.1}{6.1} & \mSD{22.5}{8.1} & \mSDb{67.0}{11.2} & \mSD{35.2}{14.3} \\
\midrule
\multirow{5}{*}{DeepSeek-v4-Flash} & Zero-shot & \mSD{61.8}{27.2} & \mSD{85.2}{15.4} & \mSD{19.4}{8.0} & \mSD{70.1}{6.6} & \mSDu{53.5}{36.1} \\
 & Instruction & \mSD{62.4}{17.6} & \mSD{80.9}{17.9} & \mSD{20.0}{7.5} & \mSDu{69.2}{5.4} & \mSD{41.2}{27.6} \\
 & CoT & \mSD{49.5}{19.7} & \mSDu{90.4}{4.5} & \mSDb{21.1}{9.5} & \mSD{70.5}{7.7} & \mSD{48.9}{29.8} \\
 & One-shot$^\dagger$ & \mSDu{81.7}{11.5} & \mSD{85.6}{15.4} & \mSDu{20.1}{9.1} & \mSD{70.8}{6.0} & \mSDb{54.7}{36.2} \\
 & Completion$^\dagger$ & \mSDb{92.5}{6.9} & \mSDb{92.0}{6.1} & \mSD{19.8}{6.1} & \mSDb{65.1}{11.0} & \mSD{38.8}{18.0} \\
\midrule
\multirow{5}{*}{Gemma-4-26B} & Zero-shot & \mSD{20.7}{11.3} & \mSDu{80.2}{10.5} & \mSDu{20.2}{8.0} & \mSDu{70.8}{8.0} & \mSD{34.3}{25.4} \\
 & Instruction & \mSD{25.0}{12.8} & \mSD{74.8}{13.5} & \mSD{17.6}{7.6} & \mSD{72.5}{4.6} & \mSD{29.6}{16.7} \\
 & CoT & \mSD{21.3}{10.9} & \mSD{79.6}{14.5} & \mSD{19.3}{7.3} & \mSD{71.6}{6.0} & \mSDb{37.5}{29.6} \\
 & One-shot$^\dagger$ & \mSDb{57.2}{13.2} & \mSD{79.6}{14.9} & \mSD{20.1}{7.9} & \mSD{74.0}{5.2} & \mSDu{34.6}{19.5} \\
 & Completion$^\dagger$ & \mSDu{48.9}{11.7} & \mSDb{83.1}{10.7} & \mSDb{21.2}{5.6} & \mSDb{67.0}{10.2} & \mSD{26.2}{13.8} \\
\midrule
\multirow{5}{*}{\textit{All models}} & \textit{Zero-shot} & \mSD{61.0}{34.8} & \mSD{86.7}{10.1} & \mSDu{22.7}{8.3} & \mSDu{71.6}{7.2} & \mSD{41.8}{25.9} \\
 & \textit{Instruction} & \mSD{61.9}{31.4} & \mSD{83.9}{12.7} & \mSD{21.0}{8.0} & \mSD{72.2}{6.3} & \mSD{39.8}{27.6} \\
 & \textit{CoT} & \mSD{54.0}{33.0} & \mSDu{88.4}{9.2} & \mSD{21.8}{8.2} & \mSD{71.9}{7.3} & \mSDu{44.0}{25.9} \\
 & \textit{One-shot} & \mSDu{82.9}{18.4} & \mSD{87.0}{11.5} & \mSDb{22.9}{9.2} & \mSD{72.4}{6.9} & \mSDb{47.2}{30.1} \\
 & \textit{Completion} & \mSDb{83.6}{21.6} & \mSDb{88.7}{7.9} & \mSD{22.1}{6.7} & \mSDb{67.3}{10.8} & \mSD{33.7}{15.0} \\
\bottomrule
\end{tabular*}
\caption{Automatic metrics per model and prompting strategy (mean (SD) across the eight forms, seven for Meter, since free verse has no meter; Meter/Dist-2/Nov-2 (corpus novelty)/P-SS reported as \%; P-SS = pairwise semantic similarity across generated poems). \textbf{Bold}/\underline{underline} mark the best/second-best strategy within each model; for perplexity they mark the highest values, i.e., the least predictable text, which we read against the human reference (Table~\ref{tab:human_ref}) and not as better in itself. $^\dagger$: strategy conditioned on a human-authored exemplar.}
\label{tab:automatic_metrics}
\end{table*}

\subsubsection{Distributional Metrics}
\label{sec:diversity-metrics}

Metrical adherence does not reveal whether formally compliant outputs are lexically narrow, semantically repetitive, or unusually predictable. We measure lexical diversity, corpus-relative novelty, semantic homogeneity, and predictability. 
Formal definitions and implementation details appear in Appendix~\ref{app:distributional-metrics}.

\paragraph{Lexical diversity and novelty.}
Following \citet{zhang2024llmbasedmultiagentpoetrygeneration}, we compute Distinct-$n$, the proportion of unique $n$-grams among all generated $n$-grams, and Novelty-$n$, the proportion of generated $n$-gram tokens absent from the Ganjoor corpus of classical Persian poetry \citep{jamadi2025persianpoetryganjoor}. Distinct-$n$ measures variation among generations. Novelty-$n$ separates variation that introduces unattested phrasing from variation that reuses familiar expressions from the classical corpus. Neither is a quality metric in isolation. Distinct-$n$ depends on how many poems are pooled, so we compare human and generated poems at equal pool size. For the human reference poems, Novelty-$n$ is computed against the corpus with these poems removed; removing them changes the generated poems' Novelty-$2$ by at most $0.1$ points. We refer to Novelty-$n$ as corpus novelty; it is unrelated to the reader-rated dimension \textsc{freshness} (Section~\ref{sec:aesthetic}).

\paragraph{Pairwise semantic similarity.}
Lexical measures may miss semantically repetitive paraphrases. We compute mean pairwise cosine similarity between poem embeddings from \texttt{gemma-embedding-300m} \cite{vera2025embeddinggemmapowerfullightweighttext}. Comparisons are restricted to outputs with the same form and theme under a given model--strategy condition, then averaged across themes. High similarity indicates that independent generations converge on similar treatments of the same subject despite lexical variation; low similarity indicates more varied semantic treatments.

\paragraph{Perplexity.}
For each poem, we compute length-normalized perplexity under fixed base language models (Eq.~\ref{eq:ppl} in the appendix).
Perplexity is the exponentiated mean negative log probability assigned by the scorer: lower values indicate text that is more probable under that scorer's distribution. It is not a direct quality measure. It captures a property that diversity and corpus novelty do not, namely how surprising the text is relative to a language model's learned expectations.

Absolute perplexity is difficult to interpret across forms and scoring models. We therefore compare generated poems with human-authored poems of the same forms, treating the latter as a form-specific reference distribution and not as a quality ceiling. We score with three base models (\texttt{Llama-3.1-8B} \cite{grattafiori2024llama3herdmodels}, \texttt{Qwen2.5-7B} \cite{qwen2025qwen25technicalreport}, and \texttt{Gemma-3-4B} \cite{team2026gemma}) to test whether conclusions depend on the scorer. We show \texttt{Llama-3.1-8B} in the main text, report all scorers in Table~\ref{tab:ppl_scorers}, and note any qualitative disagreement.
\subsubsection{Aesthetic Evaluation}
\label{sec:aesthetic}

Automatic metrics capture meter accuracy and distributional properties, but not all aspects of poetic quality. We apply the same rubric to human readers and an LLM judge, enabling dimension-specific comparisons of their evaluations.

\paragraph{Rubric.}
Our rubric draws on the Persian traditions of \textit{Bayan} (imagery) and \textit{Badi'e} \citep{shamisa2024bayan,shamisa1999badi}. Following \citet{shafiei1993sovar}, it evaluates the quality rather than the mere presence of poetic devices. Annotators assign five $1$--$5$ analytic scores: image-level \textsc{freshness} (whether images are fresh or repetitive; named \textit{novelty} in the prompts), \textsc{emotion}, and \textsc{naturalness}; and poem-level \textsc{cohesion} and \textsc{music}. They also provide a holistic \textsc{overall} score before the analytic ratings, intended to capture an initial impression rather than an average of component scores. Annotators justify each rating in free text and are instructed not to reward device count.

\paragraph{Annotators and judge.}
Four human annotators score each poem. The LLM judge is \texttt{claude-sonnet-5} \citep{anthropic2026sonnet5}, which receives the same Persian rubric and instructions, including to ignore meter and rhyme, avoid rewarding length or device count, and use the full rating scale. The judge is not one of the models that generated the rated poems. We run it three times at temperature $1.0$ to estimate its self-consistency. The English translation of the judge prompt appears in Appendix~\ref{sec:appendix-prompts}.

\paragraph{Sample.}
The evaluation covers $32$ poems: four from each of the eight forms, on distinct themes, all generated by Gemini-3.5-Flash under One-shot prompting. The sample is designed to test the judge, not to estimate quality across poems. A judge that scores a dimension systematically higher or lower than readers, or ranks poems differently from them, shows this in a small controlled sample as well as in a large one. The judge's agreement across repeated runs shows that its behavior on each dimension is stable.

\section{Results}
\label{sec:results}

We report meter accuracy, lexical and semantic distribution, and predictability, compare generated with human poems on these measures, and then turn to the aesthetic evaluation. Table~\ref{tab:automatic_metrics} reports the automatic metrics.

\subsection{Meter Accuracy}
\label{sec:res-meter}

Strategies separate by exemplar presence. Averaged across models and forms, One-shot and Completion reach $82.9\%$ and $83.6\%$ meter accuracy, versus $61.0\%$ for Zero-shot, $61.9\%$ for Instruction, and $54.0\%$ for Chain-of-Thought. An exemplar adds about $22$ points over Zero-shot. The full symbolic specification improves on merely naming the meter by only $0.9$ points.

Instruction stays close to Zero-shot for every model, while One-shot raises meter accuracy substantially (Table~\ref{tab:automatic_metrics}). The largest gain is for Gemma-4-26B, from $20.7\%$ to $57.2\%$. Gemini-3.5-Flash is near ceiling under every strategy, and exemplars also reduce between-form variability for GPT-5.4 and DeepSeek-v4-Flash. Chain-of-Thought is weakest overall, and Completion has no consistent advantage over One-shot.

\subsection{Lexical Diversity and Novelty}

Instruction lowers lexical variety without improving meter. It has the lowest Distinct-2 for three models and the lowest aggregate Novelty-2 ($21.0\%$, versus $22.7\%$ for Zero-shot). One-shot matches Zero-shot on Distinct-2 ($87.0\%$ versus $86.7\%$) and Novelty-2 ($22.9\%$ versus $22.7\%$) while adding $22$ points of meter accuracy.

Chain-of-Thought often increases Distinct-2 but not Novelty-2, so lexical variation and novelty against the corpus are distinct properties. One-shot also exceeds Completion on Novelty-2 for three models, consistent with continuation staying closer to its human seed.

\begin{table}[t]
\centering
\small
\setlength\tabcolsep{3pt}
\begin{tabular*}{\columnwidth}{@{\extracolsep{\fill}} l rr rr rr @{}}
\toprule
& \multicolumn{2}{c}{Dist-2 (\%)} & \multicolumn{2}{c}{Nov-2 (\%)} & \multicolumn{2}{c}{PPL-Llama} \\
\cmidrule(lr){2-3} \cmidrule(lr){4-5} \cmidrule(lr){6-7}
Form & Hum. & Gen. & Hum. & Gen. & Hum. & Gen. \\
\midrule
Ghazal   & 74.4 & 64.3 & 17.2 & 19.8 & 37.7  & 24.5 \\
Qasida   & 77.4 & 57.1 & 25.1 & 20.2 & 39.9  & 21.9 \\
Masnavi  & 83.8 & 74.8 & 23.4 & 19.5 & 48.5  & 29.1 \\
Qit'a    & 88.2 & 77.6 & 26.7 & 20.5 & 88.0  & 35.5 \\
Ruba'i   & 88.5 & 81.3 & 19.3 & 17.8 & 70.8  & 54.0 \\
Do-bayti & 87.5 & 80.4 & 32.6 & 18.2 & 105.4 & 51.3 \\
Tak-bayt & 94.5 & 86.6 & 10.8 & 18.5 & 230.0 & 91.4 \\
\midrule
\textit{All} & \textit{84.9} & \textit{74.6} & \textit{22.1} & \textit{19.2} & \textit{88.6} & \textit{43.9} \\
\bottomrule
\end{tabular*}
\caption{Human reference poems (Hum.) versus generated poems (Gen.) per form. Gen.\ pools all $320$ poems of a form ($4$ models $\times$ $5$ strategies). Distinct-2 is computed at equal pool size; Novelty-2 of human poems is computed against the classical corpus without the reference poems; perplexity is under Llama-3.1-8B. \textit{All}: mean over the seven forms with human poems (Table~\ref{tab:automatic_metrics} also includes free verse). Per-strategy perplexity is in Appendix Table~\ref{tab:human_vs_generated_ppl}.}
\label{tab:human_ref}
\end{table}

\subsection{Semantic Similarity and Predictability}

Completion has the lowest P-SS for every model, because each of its poems starts from a different human seed. This does not show that continuation is more creative. Unanchored outputs, in contrast, tend to converge on similar treatments of a theme.

One-shot has the highest perplexity for three models and in aggregate ($47.2$ versus $41.8$ for Zero-shot), and Completion has the lowest for every model. Continuation can produce semantically varied outputs with more predictable phrasing. One-shot is also the highest or joint-highest strategy in six of seven forms (Appendix Table~\ref{tab:human_vs_generated_ppl}), so its advantage is not driven by a single form. Llama-3.1-8B and Gemma-3-4B largely agree on this ordering, but Qwen2.5-7B does not for two models, so we treat the One-shot effect as suggestive.

\subsection{What the Metrics Agree and Disagree About}

The metrics do not give a single ranking of prompting strategies. Completion combines high meter accuracy and low P-SS with the lowest perplexity, whereas One-shot has high corpus novelty and perplexity. Semantic variation across outputs and token-level predictability capture different properties.

Meter accuracy does not cost diversity. Gemini-3.5-Flash has the highest score on both meter accuracy and Distinct-2. The lexical cost is specific to Instruction. No model is best on every measure.

\begin{table*}[t]
\centering
\small
\setlength\tabcolsep{4pt}
\begin{tabular*}{\textwidth}{@{\extracolsep{\fill}} l ccc cc ccc @{}}
\toprule
& \multicolumn{3}{c}{\textit{Human panel}} & \multicolumn{2}{c}{\textit{LLM judge}} & \multicolumn{3}{c}{\textit{Judge--panel agreement}} \\
\cmidrule(lr){2-4} \cmidrule(lr){5-6} \cmidrule(lr){7-9}
Dimension & ICC$_{(A,k)}$ & $\alpha$ & $M$ (SD) & ICC$_{(A,k)}$ & $M$ (SD) & $r$ & $\rho$ & $r_{\text{dis}}$ \\
\midrule
Overall     & 0.61 & 0.25 & \mSD{3.47}{1.11} & 0.86 & \mSD{2.28}{0.47} & 0.17\phantom{**} & 0.12\phantom{**} & 0.24 \\
Freshness   & 0.43 & 0.15 & \mSD{3.05}{1.10} & 0.93 & \mSD{1.81}{0.84} & 0.53** & 0.61** & 0.84 \\
Emotion     & 0.37 & 0.11 & \mSD{3.37}{1.03} & 0.86 & \mSD{2.18}{0.50} & 0.16\phantom{**} & 0.25\phantom{**} & 0.28 \\
Cohesion    & 0.58 & 0.24 & \mSD{3.75}{1.03} & 0.95 & \mSD{3.07}{0.91} & 0.50** & 0.51** & 0.67 \\
Naturalness & 0.56 & 0.17 & \mSD{3.41}{1.19} & 0.83 & \mSD{2.86}{0.59} & 0.49** & 0.51** & 0.72 \\
Music       & 0.66 & 0.33 & \mSD{3.75}{1.17} & 0.75 & \mSD{2.44}{0.54} & 0.28\phantom{**} & 0.28\phantom{**} & 0.39 \\
\bottomrule
\end{tabular*}
\caption{Reliability and judge--panel agreement per dimension ($5$-point scale; $n=32$ poems). Human panel: ICC$_{(A,k)}$ and Krippendorff's $\alpha$ over $4$ annotators; $M$ (SD) over $128$ ratings ($4$ annotators $\times$ $32$ poems). LLM judge: ICC$_{(A,k)}$ is self-consistency across $3$ runs; $M$ (SD) over $96$ ratings ($3$ runs $\times$ $32$ poems). Human agreement is weaker than judge self-consistency on every dimension, and weakest for \textit{emotion} and \textit{freshness}. $r,\rho$: Pearson/Spearman correlation between per-poem means (\textsuperscript{**}$p<0.01$; others n.s.\ at $p<0.05$). $r_{\text{dis}}$: $r$ disattenuated for measurement unreliability using the two ICC$_{(A,k)}$ values (Appendix~\ref{app:disattenuation}).}
\label{tab:reliability}
\label{tab:alignment}
\end{table*}

\subsection{Generated and Human Poems Across Measures}
\label{sec:res-human}

Following \citet{marecek-etal-2025-evaluation}, we read each measure against human poetry of the same form instead of treating higher values as better. Table~\ref{tab:human_ref} compares the $2{,}240$ generated poems of the seven classical forms with $1{,}024$ classical poems of the same forms from the Ganjoor corpus. Under Llama-3.1-8B, human poems have higher perplexity than generated poems in every form, averaging $88.6$ versus $43.9$. The gap does not depend on the scoring model: under Qwen2.5-7B and Gemma-3-4B as well, human poems have higher perplexity than generated poems in every form, and than the individual strategies in $104$ of $105$ form--strategy--scorer comparisons (Appendix Tables~\ref{tab:human_vs_generated_ppl} and~\ref{tab:human_ppl_scorers}). Even One-shot, the least predictable strategy, stays far below the human level ($50.5$).

The other measures show smaller gaps. At equal pool size, human poems are more varied in vocabulary in every form ($84.9\%$ versus $74.6\%$ in Distinct-2). On held-out classical verse the meter classifier reaches $98.65\%$ accuracy (\S\ref{sec:meter}), a level the strongest conditions approach ($95.4$--$97.9\%$), while the mean over all conditions is $68.7\%$. Novelty against the rest of the classical corpus is close ($22.1\%$ versus $19.2\%$). Generated poems do not simply copy the canon, but they combine words in more expected ways.

\subsection{Aesthetic Evaluation}
\label{sec:res-judge}

We evaluate $32$ poems from a single condition, Gemini-3.5-Flash under One-shot prompting. We chose this condition because it combines high meter accuracy with high lexical diversity (Table~\ref{tab:automatic_metrics}). The analysis describes judge--human agreement in this condition, not aesthetic quality or judge validity across the full model--strategy grid.

\paragraph{Reliability.}
Table~\ref{tab:reliability} reports panel ICC$_{(A,k)}$ and Krippendorff's $\alpha$. Human agreement is moderate and depends on the dimension. ICC$_{(A,k)}$ ranges from $0.37$ for \textsc{emotion} to $0.66$ for \textsc{music}, and $\alpha$ from $0.11$ to $0.33$. Annotators agree least on \textsc{emotion} and \textsc{freshness} and most on \textsc{music}, so consensus is greater for properties perceptible on the surface than for interpretive ones.

Across three runs at temperature $1.0$, the judge attains ICC$_{(A,k)}$ of $0.75$--$0.95$, above human within-panel agreement on every dimension. A consistent judge may still disagree with human readers, which we test next.

\paragraph{Alignment with the panel.}
The judge assigns lower scores than the human panel on every dimension (by $0.54$--$1.31$ points) and uses a narrower range (SD $0.47$--$0.91$, versus $1.03$--$1.19$). Its absolute scores are poorly calibrated to the human scale, and we focus on relative ordering. Most of this gap is a uniform offset: it accounts for $70$--$76\%$ of the squared judge--panel difference on \textsc{overall}, \textsc{freshness}, \textsc{emotion}, and \textsc{music}, and per-rater $z$-normalization removes it without changing any correlation.

Raw judge--panel correlations are significant for \textsc{freshness} ($r=0.53$), \textsc{cohesion} ($r=0.50$), and \textsc{naturalness} ($r=0.49$), but not for \textsc{overall}, \textsc{emotion}, or \textsc{music} (Table~\ref{tab:alignment}). Bootstrap $95\%$ intervals over poems exclude zero for exactly these three dimensions, and removing any one annotator leaves the pattern unchanged ($r=0.43$--$0.57$ for the aligned dimensions, $0.06$--$0.33$ for the others; Appendix~\ref{app:judge-robustness}). With a fifth annotator added, the same three dimensions have the highest correlations ($0.47$--$0.60$, versus $0.13$--$0.27$; Appendix Table~\ref{tab:fifth-annotator}). Reliability-corrected correlations (Appendix~\ref{app:disattenuation}) preserve strong alignment for \textsc{cohesion} and \textsc{naturalness} ($r_{\mathrm{dis}}=0.67$ and $0.72$). They are also high for \textsc{freshness} ($0.84$), although its low human reliability and the $n=32$ sample make this estimate exploratory.

The judge is therefore useful for ranking poems on freshness, cohesion, and naturalness, but not on holistic quality, emotional force, or musicality. Its failure on \textsc{overall} matters most, since a single holistic judge score cannot replace human evaluation in this setting. These conclusions are limited to one model--strategy condition.

\paragraph{What readers find weakest.}
Readers rate freshness lower than every other dimension ($3.05$ versus $3.37$--$3.75$; all $p<0.02$, Wilcoxon signed-rank), and so does the judge ($1.81$ versus $2.18$--$3.07$). Freshness is also the dimension on which the two agree most ($r=0.53$). Even in the strongest condition, freshness is what readers find missing, and it is the property on which generated poems differ most from human poems (\S\ref{sec:res-human}).

\section{Discussion}
\label{sec:discussion}

\paragraph{Where generated Persian poetry stands.}
Read together, the measures place generated poems close to classical verse on what can be counted and far from it on what readers notice. Form can be reached: with an exemplar, the strongest models score within a few points of the classifier's accuracy on held-out classical verse. It is not reached by every model, since Gemma-4-26B stays at $57.2\%$ even with an exemplar. Generated poems are somewhat less diverse than classical poems at equal pool size, but they produce wording absent from the classical corpus at a rate close to that of the poets. The largest difference lies in how words are combined. Generated poems are far more predictable than classical poems in every form, and readers rate freshness as their weakest quality even in the strongest condition. The models do not simply copy the canon; what they lack is surprise in how familiar words are put together.

\paragraph{What this means for evaluation.}
Diversity and corpus novelty computed on generated text alone describe these poems as varied and nearly as novel as classical poems, and so miss their main difference from human poetry. That difference appears only against a human reference and in readers' ratings. We therefore recommend reporting each automatic measure next to form-matched human poetry, as in Table~\ref{tab:human_ref}, and reading perplexity as a distance from the human level, not as a score to maximize. An LLM judge is consistent and tracks readers on freshness, cohesion, and naturalness, so it can rank poems on these qualities. Overall quality, emotion, and music still need human readers.

\paragraph{What remains open.}
Three directions follow from these results. Generation methods should raise surprise while keeping the meter, and their effect can be measured against the human perplexity level in our benchmark. Smaller open models need better ways to learn form, since the gap between Gemma-4-26B and the other models persists under every strategy. Evaluation of emotion, music, and overall quality needs larger human studies and judges calibrated for each quality. Because the grid, prompts, human reference, and ratings are released, each of these can be tested under the same conditions.

\section{Conclusion}
\label{sec:conclusion}

We compared $2{,}560$ LLM-generated Persian poems with classical poetry on form, vocabulary, predictability, and reader judgments. The picture is consistent across measures. Form can be taught by example: one human exemplar raises meter accuracy by more than $20$ points, whereas a full symbolic description of the meter does not help, and the strongest conditions come close to classical verse. Generated poems also use varied vocabulary and introduce wording absent from the classical corpus almost as often as human poems do. They differ most in predictability. Their wording is far more expected than that of the classical poets in every form, and readers rate freshness as their weakest quality. An LLM judge can stand in for readers on freshness, cohesion, and naturalness, but not on overall quality, emotion, or music.

The released benchmark, poems, human reference, ratings, and code let new models and methods be placed on the same map.

\section*{Limitations}

Meter is recognized by a classifier and not by a rule. This makes scoring at
this scale possible but bounds what we can claim. The classifier recognizes
only our eight target meters plus an \textsc{Other} class, so a generation in
an unusual but legitimate meter is scored as a failure.

Our perplexity results depend on the choice of scorer. The strategy ordering
agrees closely under Llama-3.1-8B and Gemma-3-4B but not under Qwen2.5-7B,
so the One-shot advantage on this metric should be treated as suggestive.
The human-reference gap does not depend on this ordering: it holds in every
form under all three scorers.

The aesthetic evaluation rests on $32$ poems from a single condition. It
supports the human--judge comparison it was designed for, but licenses no
cross-model or cross-strategy aesthetic comparison. Because the condition
was selected using the automatic metrics, any correlation between automatic
and human scores is attenuated. Human agreement is moderate
($\alpha < 0.35$ throughout), which bounds what any instrument could achieve
here. With $32$ poems and four annotators, reliability and correlation
estimates carry wide confidence intervals; our conclusions rest on their sign
and relative size. We strengthen the human ratings with a fifth rater,
bootstrap intervals, and leave-one-rater-out analyses
(Appendix~\ref{app:judge-robustness}), but conclusions about aesthetic
quality in other conditions remain to be tested with human readers. Readers
rated only generated poems, so their low freshness ratings are not a direct
comparison with human poetry.

Finally, our results characterize four instruction-tuned models at one point
in time, on one tradition, with Persian prompts at temperature $1.0$. We test
a single exemplar. Whether several exemplars add to this gain, and whether
English prompts or a lower temperature change the ordering of strategies,
remain open, as does whether the findings extend to other quantitative-meter
traditions.

\section*{Acknowledgments}

We thank the volunteer annotators who rated the poems for their time and
care.

\bibliography{custom}

@misc{chen2024evaluatingdiversityautomaticpoetry,
      title={Evaluating Diversity in Automatic Poetry Generation}, 
      author={Yanran Chen and Hannes Gröner and Sina Zarrieß and Steffen Eger},
      year={2024},
      eprint={2406.15267},
      archivePrefix={arXiv},
      primaryClass={cs.CL},
      url={https://arxiv.org/abs/2406.15267}, 
}

@misc{sawicki2025largelanguagemodelsoutperform,
      title={Can Large Language Models Outperform Non-Experts in Poetry Evaluation? A Comparative Study Using the Consensual Assessment Technique}, 
      author={Piotr Sawicki and Marek Grześ and Dan Brown and Fabrício Góes},
      year={2025},
      eprint={2502.19064},
      archivePrefix={arXiv},
      primaryClass={cs.CL},
      url={https://arxiv.org/abs/2502.19064}, 
}

@misc{zhang2024llmbasedmultiagentpoetrygeneration,
      title={LLM-based multi-agent poetry generation in non-cooperative environments}, 
      author={Ran Zhang and Steffen Eger},
      year={2024},
      eprint={2409.03659},
      archivePrefix={arXiv},
      primaryClass={cs.CL},
      url={https://arxiv.org/abs/2409.03659}, 
}

@article{SHAHRESTANI2025103222,
title = {Prosody recognition in Persian poetry},
journal = {Speech Communication},
volume = {170},
pages = {103222},
year = {2025},
issn = {0167-6393},
doi = {https://doi.org/10.1016/j.specom.2025.103222},
url = {https://www.sciencedirect.com/science/article/pii/S0167639325000378},
author = {Mohammadreza Shahrestani and Mostafa {Haghir Chehreghani}}
}

@inproceedings{rezaei2026chaame,
  title={Chaame: A Dataset for Rhyme and Radif Recognition in Persian Poetry},
  author={Rezaei, Alireza and Bastanfard, Azam},
  booktitle={2026 12th International Conference on Web Research (ICWR)},
  pages={76--81},
  year={2026},
  organization={IEEE}
}

@article{khanmohammadi2023prose2poem,
  title={Prose2Poem: the blessing of transformers in translating prose to Persian poetry},
  author={Khanmohammadi, Reza and Mirshafiee, Mitra Sadat and Rezaee Jouryabi, Yazdan and Mirroshandel, Seyed Abolghasem},
  journal={ACM Transactions on Asian and Low-Resource Language Information Processing},
  volume={22},
  number={6},
  pages={1--18},
  year={2023},
  publisher={ACM New York, NY}
}

@inproceedings{al-ghallabi-etal-2025-fann,
    title = "Fann or Flop: A Multigenre, Multiera Benchmark for {A}rabic Poetry Understanding in {LLM}s",
    author = "Al Ghallabi, Wafa  and
      Thawkar, Ritesh  and
      Ghaboura, Sara  and
      More, Ketan Pravin  and
      Thawakar, Omkar  and
      Cholakkal, Hisham  and
      Khan, Salman  and
      Anwer, Rao Muhammad",
    editor = "Christodoulopoulos, Christos  and
      Chakraborty, Tanmoy  and
      Rose, Carolyn  and
      Peng, Violet",
    booktitle = "Proceedings of the 2025 Conference on Empirical Methods in Natural Language Processing",
    month = nov,
    year = "2025",
    address = "Suzhou, China",
    publisher = "Association for Computational Linguistics",
    url = "https://aclanthology.org/2025.emnlp-main.1023/",
    doi = "10.18653/v1/2025.emnlp-main.1023",
    pages = "20224--20244",
    ISBN = "979-8-89176-332-6"
}

@inproceedings{nobakhtian2025evaluating,
  title={Evaluating Cultural Knowledge and Reasoning in LLMs Through Persian Allusions},
  author={Nobakhtian, Melika and Yaghoobzadeh, Yadollah and Pilehvar, Mohammad Taher},
  booktitle={Findings of the Association for Computational Linguistics: EMNLP 2025},
  pages={25725--25737},
  year={2025}
}

@article{ghahroodi2024khayyam,
  title={Khayyam Challenge (PersianMMLU): Is your LLM truly wise to the Persian language?},
  author={Ghahroodi, Omid and Nouri, Marzia and Sanian, Mohammad Vali and Sahebi, Alireza and Dastgheib, Doratossadat and Asgari, Ehsaneddin and Baghshah, Mahdieh Soleymani and Rohban, Mohammad Hossein},
  journal={arXiv preprint arXiv:2404.06644},
  year={2024}
}

@inproceedings{tourajmehr-etal-2025-evaluating,
    title = "Evaluating the Creativity of {LLM}s in {P}ersian Literary Text Generation",
    author = "Tourajmehr, Armin  and
      Modarres, Mohammad Reza  and
      Yaghoobzadeh, Yadollah",
    editor = "Christodoulopoulos, Christos  and
      Chakraborty, Tanmoy  and
      Rose, Carolyn  and
      Peng, Violet",
    booktitle = "Findings of the Association for Computational Linguistics: EMNLP 2025",
    month = nov,
    year = "2025",
    address = "Suzhou, China",
    publisher = "Association for Computational Linguistics",
    url = "https://aclanthology.org/2025.findings-emnlp.796/",
    doi = "10.18653/v1/2025.findings-emnlp.796",
    pages = "14762--14774",
    ISBN = "979-8-89176-335-7"
}

@inproceedings{jagadeeshan2026chandomitra,
  title={Chandomitra: Towards Generating Structured Sanskrit Poetry from Natural Language Inputs},
  author={Jagadeeshan, Manoj Balaji and Bhatia, Samarth and Ray, Pretam and Surana, Harshul Raj and Mishra, Priya and Kulkarni, Annarao and Ramakrishnan, Ganesh and Ap, Prathosh and Goyal, Pawan and others},
  booktitle={Proceedings of the 19th Conference of the European Chapter of the Association for Computational Linguistics (Volume 1: Long Papers)},
  pages={518--534},
  year={2026}
}

@misc{panahandeh2023tppoettransformerbasedpersianpoem,
      title={TPPoet: Transformer-Based Persian Poem Generation using Minimal Data and Advanced Decoding Techniques}, 
      author={Amir Panahandeh and Hanie Asemi and Esmaeil Nourani},
      year={2023},
      eprint={2312.02125},
      archivePrefix={arXiv},
      primaryClass={cs.CL},
      url={https://arxiv.org/abs/2312.02125}, 
}

@article{kalhor2026ghazalbench,
  title={GhazalBench: Evaluating LLM Understanding and Canonical Surface-Form Access in Persian Ghazals},
  author={Kalhor, Ghazal and Yaghoobzadeh, Yadollah},
  journal={arXiv preprint arXiv:2603.09979},
  year={2026}
}

@inproceedings{qu2026poetone,
  title={Poetone: A framework for constrained generation of structured chinese songci with llms},
  author={Qu, Zhan and Yuan, Shuzhou and F{\"a}rber, Michael},
  booktitle={Proceedings of the AAAI Conference on Artificial Intelligence},
  volume={40},
  number={39},
  pages={32764--32772},
  year={2026}
}

@article{jiang2026artificial,
  title={Artificial hivemind: The open-ended homogeneity of language models (and beyond)},
  author={Jiang, Liwei and Chai, Yuanjun and Li, Margaret and Liu, Mickel and Fok, Raymond and Dziri, Nouha and Tsvetkov, Yulia and Sap, Maarten and Choi, Yejin},
  journal={Advances in Neural Information Processing Systems},
  volume={38},
  year={2026}
}

@inproceedings{chen2025benchmarking,
  title={Benchmarking llms for translating classical chinese poetry: Evaluating adequacy, fluency, and elegance},
  author={Chen, Andong and Lou, Lianzhang and Chen, Kehai and Bai, Xuefeng and Xiang, Yang and Yang, Muyun and Zhao, Tiejun and Zhang, Min},
  booktitle={Proceedings of the 2025 Conference on Empirical Methods in Natural Language Processing},
  pages={33007--33024},
  year={2025}
}

@inproceedings{klumpp-2026-quantitative-analysis,
    title = "Quantitative Analysis of Rhyme and Metre in {LLM}-generated Translations of Poetry",
    author = "Klumpp, Jan-Felix",
    editor = "Alves, Diego  and
      Bizzoni, Yuri  and
      Degaetano-Ortlieb, Stefania  and
      Kazantseva, Anna  and
      Pagel, Janis  and
      Szpakowicz, Stan",
    booktitle = "Proceedings of the 10th Joint {SIGHUM} Workshop on Computational Linguistics for Cultural Heritage, Social Sciences, Humanities and Literature 2026",
    month = mar,
    year = "2026",
    address = "Rabat, Morocco",
    publisher = "Association for Computational Linguistics",
    url = "https://aclanthology.org/2026.latechclfl-1.18/",
    doi = "10.18653/v1/2026.latechclfl-1.18",
    pages = "189--201",
    ISBN = "979-8-89176-373-9"
}

@inproceedings{wang2026can,
  title={Can ChatGPT Really Understand Modern Chinese Poetry?},
  author={Wang, Shanshan and Wong, Derek F and Yao, Jingming and Chao, Lidia S},
  booktitle={Findings of the Association for Computational Linguistics: EACL 2026},
  pages={4152--4162},
  year={2026}
}

@inproceedings{amina-etal-2025-form,
    title = "Form-aware Poetic Generation for {B}angla",
    author = "Amina  and
      Abdullah  and
      Al Mushabbir, Mueeze  and
      Ahmed, Sabbir",
    editor = "Alam, Firoj  and
      Kar, Sudipta  and
      Chowdhury, Shammur Absar  and
      Hassan, Naeemul  and
      Hoque, Enamul  and
      Laskar, Md Tahmid Rahman  and
      Mohiuddin, Tasnim  and
      Rony, Md Rashad Al Hasan",
    booktitle = "Proceedings of the Second Workshop on Bangla Language Processing (BLP-2025)",
    month = dec,
    year = "2025",
    address = "Mumbai, India",
    publisher = "Association for Computational Linguistics",
    url = "https://aclanthology.org/2025.banglalp-1.30/",
    doi = "10.18653/v1/2025.banglalp-1.30",
    pages = "366--372",
    ISBN = "979-8-89176-314-2"
}

@book{shafiei1993sovar,
  author    = {Shafiei Kadkani, Mohammad-Reza},
  title     = {{\d S}ovar-e Khiy\=al dar She'r-e F\=arsi [Imagery in Persian Poetry]},
  publisher = {Agah},
  address   = {Tehran},
  year      = {1993},
  note      = {In Persian}
}

@book{shamisa1999badi,
  author    = {Shamisa, Sirus},
  title     = {Neg\=ahi T\=aze be Bad\=i' [A New Look at Bad\=i']},
  publisher = {Ferdows},
  address   = {Tehran},
  year      = {1999},
  edition   = {12},
  note      = {In Persian}
}

@book{shamisa2024bayan,
  author    = {Shamisa, Sirus},
  title     = {Bay\=an [Bay\=an: The Science of Poetic Imagery]},
  publisher = {Mitra},
  address   = {Tehran},
  year      = {2024},      
  edition   = {4},
  isbn      = {978-964-8417-73-9},
  note      = {In Persian}
}

@misc{jamadi2025persianpoetryganjoor,
  author       = {Jamadi, Amirreza},
  title        = {Persian Poetry Corpus from Ganjoor},
  year         = {2025},
  publisher    = {Kaggle},
  howpublished = {\url{https://www.kaggle.com/datasets/amirrezajamadi/persian-poetry-corpus-from-ganjoor}},
  note         = {Dataset}
}

@misc{singh2026openaigpt5card,
      title={OpenAI GPT-5 System Card}, 
      author={Aaditya Singh and Adam Fry and Adam Perelman and Adam Tart and Adi Ganesh and Ahmed El-Kishky and Aidan McLaughlin and Aiden Low and AJ Ostrow and Akhila Ananthram and Akshay Nathan and Alan Luo and Alec Helyar and Aleksander Madry and Aleksandr Efremov and Aleksandra Spyra and Alex Baker-Whitcomb and Alex Beutel and Alex Karpenko and Alex Makelov and Alex Neitz and Alex Wei and Alexandra Barr and Alexandre Kirchmeyer and Alexey Ivanov and Alexi Christakis and Alistair Gillespie and Allison Tam and Ally Bennett and Alvin Wan and Alyssa Huang and Amy McDonald Sandjideh and Amy Yang and Ananya Kumar and Andre Saraiva and Andrea Vallone and Andrei Gheorghe and Andres Garcia Garcia and Andrew Braunstein and Andrew Liu and Andrew Schmidt and Andrey Mereskin and Andrey Mishchenko and Andy Applebaum and Andy Rogerson and Ann Rajan and Annie Wei and Anoop Kotha and Anubha Srivastava and Anushree Agrawal and Arun Vijayvergiya and Ashley Tyra and Ashvin Nair and Avi Nayak and Ben Eggers and Bessie Ji and Beth Hoover and Bill Chen and Blair Chen and Boaz Barak and Borys Minaiev and Botao Hao and Bowen Baker and Brad Lightcap and Brandon McKinzie and Brandon Wang and Brendan Quinn and Brian Fioca and Brian Hsu and Brian Yang and Brian Yu and Brian Zhang and Brittany Brenner and Callie Riggins Zetino and Cameron Raymond and Camillo Lugaresi and Carolina Paz and Cary Hudson and Cedric Whitney and Chak Li and Charles Chen and Charlotte Cole and Chelsea Voss and Chen Ding and Chen Shen and Chengdu Huang and Chris Colby and Chris Hallacy and Chris Koch and Chris Lu and Christina Kaplan and Christina Kim and CJ Minott-Henriques and Cliff Frey and Cody Yu and Coley Czarnecki and Colin Reid and Colin Wei and Cory Decareaux and Cristina Scheau and Cyril Zhang and Cyrus Forbes and Da Tang and Dakota Goldberg and Dan Roberts and Dana Palmie and Daniel Kappler and Daniel Levine and Daniel Wright and Dave Leo and David Lin and David Robinson and Declan Grabb and Derek Chen and Derek Lim and Derek Salama and Dibya Bhattacharjee and Dimitris Tsipras and Dinghua Li and Dingli Yu and DJ Strouse and Drew Williams and Dylan Hunn and Ed Bayes and Edwin Arbus and Ekin Akyurek and Elaine Ya Le and Elana Widmann and Eli Yani and Elizabeth Proehl and Enis Sert and Enoch Cheung and Eri Schwartz and Eric Han and Eric Jiang and Eric Mitchell and Eric Sigler and Eric Wallace and Erik Ritter and Erin Kavanaugh and Evan Mays and Evgenii Nikishin and Fangyuan Li and Felipe Petroski Such and Filipe de Avila Belbute Peres and Filippo Raso and Florent Bekerman and Foivos Tsimpourlas and Fotis Chantzis and Francis Song and Francis Zhang and Gaby Raila and Garrett McGrath and Gary Briggs and Gary Yang and Giambattista Parascandolo and Gildas Chabot and Grace Kim and Grace Zhao and Gregory Valiant and Guillaume Leclerc and Hadi Salman and Hanson Wang and Hao Sheng and Haoming Jiang and Haoyu Wang and Haozhun Jin and Harshit Sikchi and Heather Schmidt and Henry Aspegren and Honglin Chen and Huida Qiu and Hunter Lightman and Ian Covert and Ian Kivlichan and Ian Silber and Ian Sohl and Ibrahim Hammoud and Ignasi Clavera and Ikai Lan and Ilge Akkaya and Ilya Kostrikov and Irina Kofman and Isak Etinger and Ishaan Singal and Jackie Hehir and Jacob Huh and Jacqueline Pan and Jake Wilczynski and Jakub Pachocki and James Lee and James Quinn and Jamie Kiros and Janvi Kalra and Jasmyn Samaroo and Jason Wang and Jason Wolfe and Jay Chen and Jay Wang and Jean Harb and Jeffrey Han and Jeffrey Wang and Jennifer Zhao and Jeremy Chen and Jerene Yang and Jerry Tworek and Jesse Chand and Jessica Landon and Jessica Liang and Ji Lin and Jiancheng Liu and Jianfeng Wang and Jie Tang and Jihan Yin and Joanne Jang and Joel Morris and Joey Flynn and Johannes Ferstad and Johannes Heidecke and John Fishbein and John Hallman and Jonah Grant and Jonathan Chien and Jonathan Gordon and Jongsoo Park and Jordan Liss and Jos Kraaijeveld and Joseph Guay and Joseph Mo and Josh Lawson and Josh McGrath and Joshua Vendrow and Joy Jiao and Julian Lee and Julie Steele and Julie Wang and Junhua Mao and Kai Chen and Kai Hayashi and Kai Xiao and Kamyar Salahi and Kan Wu and Karan Sekhri and Karan Sharma and Karan Singhal and Karen Li and Kenny Nguyen and Keren Gu-Lemberg and Kevin King and Kevin Liu and Kevin Stone and Kevin Yu and Kristen Ying and Kristian Georgiev and Kristie Lim and Kushal Tirumala and Kyle Miller and Lama Ahmad and Larry Lv and Laura Clare and Laurance Fauconnet and Lauren Itow and Lauren Yang and Laurentia Romaniuk and Leah Anise and Lee Byron and Leher Pathak and Leon Maksin and Leyan Lo and Leyton Ho and Li Jing and Liang Wu and Liang Xiong and Lien Mamitsuka and Lin Yang and Lindsay McCallum and Lindsey Held and Liz Bourgeois and Logan Engstrom and Lorenz Kuhn and Louis Feuvrier and Lu Zhang and Lucas Switzer and Lukas Kondraciuk and Lukasz Kaiser and Manas Joglekar and Mandeep Singh and Mandip Shah and Manuka Stratta and Marcus Williams and Mark Chen and Mark Sun and Marselus Cayton and Martin Li and Marvin Zhang and Marwan Aljubeh and Matt Nichols and Matthew Haines and Max Schwarzer and Mayank Gupta and Meghan Shah and Melody Y. Guan and Melody Huang and Meng Dong and Mengqing Wang and Mia Glaese and Micah Carroll and Michael Lampe and Michael Malek and Michael Sharman and Michael Zhang and Michele Wang and Michelle Pokrass and Mihai Florian and Mikhail Pavlov and Miles Wang and Ming Chen and Mingxuan Wang and Minnia Feng and Mo Bavarian and Molly Lin and Moose Abdool and Mostafa Rohaninejad and Nacho Soto and Natalie Staudacher and Natan LaFontaine and Nathan Marwell and Nelson Liu and Nick Preston and Nick Turley and Nicklas Ansman and Nicole Blades and Nikil Pancha and Nikita Mikhaylin and Niko Felix and Nikunj Handa and Nishant Rai and Nitish Keskar and Noam Brown and Ofir Nachum and Oleg Boiko and Oleg Murk and Olivia Watkins and Oona Gleeson and Pamela Mishkin and Patryk Lesiewicz and Paul Baltescu and Pavel Belov and Peter Zhokhov and Philip Pronin and Phillip Guo and Phoebe Thacker and Qi Liu and Qiming Yuan and Qinghua Liu and Rachel Dias and Rachel Puckett and Rahul Arora and Ravi Teja Mullapudi and Raz Gaon and Reah Miyara and Rennie Song and Rishabh Aggarwal and RJ Marsan and Robel Yemiru and Robert Xiong and Rohan Kshirsagar and Rohan Nuttall and Roman Tsiupa and Ronen Eldan and Rose Wang and Roshan James and Roy Ziv and Rui Shu and Ruslan Nigmatullin and Saachi Jain and Saam Talaie and Sam Altman and Sam Arnesen and Sam Toizer and Sam Toyer and Samuel Miserendino and Sandhini Agarwal and Sarah Yoo and Savannah Heon and Scott Ethersmith and Sean Grove and Sean Taylor and Sebastien Bubeck and Sever Banesiu and Shaokyi Amdo and Shengjia Zhao and Sherwin Wu and Shibani Santurkar and Shiyu Zhao and Shraman Ray Chaudhuri and Shreyas Krishnaswamy and Shuaiqi and Xia and Shuyang Cheng and Shyamal Anadkat and Simón Posada Fishman and Simon Tobin and Siyuan Fu and Somay Jain and Song Mei and Sonya Egoian and Spencer Kim and Spug Golden and SQ Mah and Steph Lin and Stephen Imm and Steve Sharpe and Steve Yadlowsky and Sulman Choudhry and Sungwon Eum and Suvansh Sanjeev and Tabarak Khan and Tal Stramer and Tao Wang and Tao Xin and Tarun Gogineni and Taya Christianson and Ted Sanders and Tejal Patwardhan and Thomas Degry and Thomas Shadwell and Tianfu Fu and Tianshi Gao and Timur Garipov and Tina Sriskandarajah and Toki Sherbakov and Tomek Korbak and Tomer Kaftan and Tomo Hiratsuka and Tongzhou Wang and Tony Song and Tony Zhao and Troy Peterson and Val Kharitonov and Victoria Chernova and Vineet Kosaraju and Vishal Kuo and Vitchyr Pong and Vivek Verma and Vlad Petrov and Wanning Jiang and Weixing Zhang and Wenda Zhou and Wenlei Xie and Wenting Zhan and Wes McCabe and Will DePue and Will Ellsworth and Wulfie Bain and Wyatt Thompson and Xiangning Chen and Xiangyu Qi and Xin Xiang and Xinwei Shi and Yann Dubois and Yaodong Yu and Yara Khakbaz and Yifan Wu and Yilei Qian and Yin Tat Lee and Yinbo Chen and Yizhen Zhang and Yizhong Xiong and Yonglong Tian and Young Cha and Yu Bai and Yu Yang and Yuan Yuan and Yuanzhi Li and Yufeng Zhang and Yuguang Yang and Yujia Jin and Yun Jiang and Yunyun Wang and Yushi Wang and Yutian Liu and Zach Stubenvoll and Zehao Dou and Zheng Wu and Zhigang Wang},
      year={2026},
      eprint={2601.03267},
      archivePrefix={arXiv},
      primaryClass={cs.CL},
      url={https://arxiv.org/abs/2601.03267}, 
}

@article{xu2026deepseek,
  title={Deepseek-v4: Towards highly efficient million-token context intelligence},
  author={Xu, Anyi and Lin, Bangcai and Xue, Bing and Wang, Bingxuan and Xu, Bingzheng and Wu, Bochao and Zhang, Bowei and Lin, Chaofan and Dong, Chen and Ling, Chenchen and others},
  journal={arXiv preprint arXiv:2606.19348},
  year={2026}
}

@misc{grattafiori2024llama3herdmodels,
      title={The Llama 3 Herd of Models}, 
      author={Aaron Grattafiori and Abhimanyu Dubey and Abhinav Jauhri and Abhinav Pandey and Abhishek Kadian and Ahmad Al-Dahle and Aiesha Letman and Akhil Mathur and Alan Schelten and Alex Vaughan and Amy Yang and Angela Fan and Anirudh Goyal and Anthony Hartshorn and Aobo Yang and Archi Mitra and Archie Sravankumar and Artem Korenev and Arthur Hinsvark and Arun Rao and Aston Zhang and Aurelien Rodriguez and Austen Gregerson and Ava Spataru and Baptiste Roziere and Bethany Biron and Binh Tang and Bobbie Chern and Charlotte Caucheteux and Chaya Nayak and Chloe Bi and Chris Marra and Chris McConnell and Christian Keller and Christophe Touret and Chunyang Wu and Corinne Wong and Cristian Canton Ferrer and Cyrus Nikolaidis and Damien Allonsius and Daniel Song and Danielle Pintz and Danny Livshits and Danny Wyatt and David Esiobu and Dhruv Choudhary and Dhruv Mahajan and Diego Garcia-Olano and Diego Perino and Dieuwke Hupkes and Egor Lakomkin and Ehab AlBadawy and Elina Lobanova and Emily Dinan and Eric Michael Smith and Filip Radenovic and Francisco Guzmán and Frank Zhang and Gabriel Synnaeve and Gabrielle Lee and Georgia Lewis Anderson and Govind Thattai and Graeme Nail and Gregoire Mialon and Guan Pang and Guillem Cucurell and Hailey Nguyen and Hannah Korevaar and Hu Xu and Hugo Touvron and Iliyan Zarov and Imanol Arrieta Ibarra and Isabel Kloumann and Ishan Misra and Ivan Evtimov and Jack Zhang and Jade Copet and Jaewon Lee and Jan Geffert and Jana Vranes and Jason Park and Jay Mahadeokar and Jeet Shah and Jelmer van der Linde and Jennifer Billock and Jenny Hong and Jenya Lee and Jeremy Fu and Jianfeng Chi and Jianyu Huang and Jiawen Liu and Jie Wang and Jiecao Yu and Joanna Bitton and Joe Spisak and Jongsoo Park and Joseph Rocca and Joshua Johnstun and Joshua Saxe and Junteng Jia and Kalyan Vasuden Alwala and Karthik Prasad and Kartikeya Upasani and Kate Plawiak and Ke Li and Kenneth Heafield and Kevin Stone and Khalid El-Arini and Krithika Iyer and Kshitiz Malik and Kuenley Chiu and Kunal Bhalla and Kushal Lakhotia and Lauren Rantala-Yeary and Laurens van der Maaten and Lawrence Chen and Liang Tan and Liz Jenkins and Louis Martin and Lovish Madaan and Lubo Malo and Lukas Blecher and Lukas Landzaat and Luke de Oliveira and Madeline Muzzi and Mahesh Pasupuleti and Mannat Singh and Manohar Paluri and Marcin Kardas and Maria Tsimpoukelli and Mathew Oldham and Mathieu Rita and Maya Pavlova and Melanie Kambadur and Mike Lewis and Min Si and Mitesh Kumar Singh and Mona Hassan and Naman Goyal and Narjes Torabi and Nikolay Bashlykov and Nikolay Bogoychev and Niladri Chatterji and Ning Zhang and Olivier Duchenne and Onur Çelebi and Patrick Alrassy and Pengchuan Zhang and Pengwei Li and Petar Vasic and Peter Weng and Prajjwal Bhargava and Pratik Dubal and Praveen Krishnan and Punit Singh Koura and Puxin Xu and Qing He and Qingxiao Dong and Ragavan Srinivasan and Raj Ganapathy and Ramon Calderer and Ricardo Silveira Cabral and Robert Stojnic and Roberta Raileanu and Rohan Maheswari and Rohit Girdhar and Rohit Patel and Romain Sauvestre and Ronnie Polidoro and Roshan Sumbaly and Ross Taylor and Ruan Silva and Rui Hou and Rui Wang and Saghar Hosseini and Sahana Chennabasappa and Sanjay Singh and Sean Bell and Seohyun Sonia Kim and Sergey Edunov and Shaoliang Nie and Sharan Narang and Sharath Raparthy and Sheng Shen and Shengye Wan and Shruti Bhosale and Shun Zhang and Simon Vandenhende and Soumya Batra and Spencer Whitman and Sten Sootla and Stephane Collot and Suchin Gururangan and Sydney Borodinsky and Tamar Herman and Tara Fowler and Tarek Sheasha and Thomas Georgiou and Thomas Scialom and Tobias Speckbacher and Todor Mihaylov and Tong Xiao and Ujjwal Karn and Vedanuj Goswami and Vibhor Gupta and Vignesh Ramanathan and Viktor Kerkez and Vincent Gonguet and Virginie Do and Vish Vogeti and Vítor Albiero and Vladan Petrovic and Weiwei Chu and Wenhan Xiong and Wenyin Fu and Whitney Meers and Xavier Martinet and Xiaodong Wang and Xiaofang Wang and Xiaoqing Ellen Tan and Xide Xia and Xinfeng Xie and Xuchao Jia and Xuewei Wang and Yaelle Goldschlag and Yashesh Gaur and Yasmine Babaei and Yi Wen and Yiwen Song and Yuchen Zhang and Yue Li and Yuning Mao and Zacharie Delpierre Coudert and Zheng Yan and Zhengxing Chen and Zoe Papakipos and Aaditya Singh and Aayushi Srivastava and Abha Jain and Adam Kelsey and Adam Shajnfeld and Adithya Gangidi and Adolfo Victoria and Ahuva Goldstand and Ajay Menon and Ajay Sharma and Alex Boesenberg and Alexei Baevski and Allie Feinstein and Amanda Kallet and Amit Sangani and Amos Teo and Anam Yunus and Andrei Lupu and Andres Alvarado and Andrew Caples and Andrew Gu and Andrew Ho and Andrew Poulton and Andrew Ryan and Ankit Ramchandani and Annie Dong and Annie Franco and Anuj Goyal and Aparajita Saraf and Arkabandhu Chowdhury and Ashley Gabriel and Ashwin Bharambe and Assaf Eisenman and Azadeh Yazdan and Beau James and Ben Maurer and Benjamin Leonhardi and Bernie Huang and Beth Loyd and Beto De Paola and Bhargavi Paranjape and Bing Liu and Bo Wu and Boyu Ni and Braden Hancock and Bram Wasti and Brandon Spence and Brani Stojkovic and Brian Gamido and Britt Montalvo and Carl Parker and Carly Burton and Catalina Mejia and Ce Liu and Changhan Wang and Changkyu Kim and Chao Zhou and Chester Hu and Ching-Hsiang Chu and Chris Cai and Chris Tindal and Christoph Feichtenhofer and Cynthia Gao and Damon Civin and Dana Beaty and Daniel Kreymer and Daniel Li and David Adkins and David Xu and Davide Testuggine and Delia David and Devi Parikh and Diana Liskovich and Didem Foss and Dingkang Wang and Duc Le and Dustin Holland and Edward Dowling and Eissa Jamil and Elaine Montgomery and Eleonora Presani and Emily Hahn and Emily Wood and Eric-Tuan Le and Erik Brinkman and Esteban Arcaute and Evan Dunbar and Evan Smothers and Fei Sun and Felix Kreuk and Feng Tian and Filippos Kokkinos and Firat Ozgenel and Francesco Caggioni and Frank Kanayet and Frank Seide and Gabriela Medina Florez and Gabriella Schwarz and Gada Badeer and Georgia Swee and Gil Halpern and Grant Herman and Grigory Sizov and Guangyi and Zhang and Guna Lakshminarayanan and Hakan Inan and Hamid Shojanazeri and Han Zou and Hannah Wang and Hanwen Zha and Haroun Habeeb and Harrison Rudolph and Helen Suk and Henry Aspegren and Hunter Goldman and Hongyuan Zhan and Ibrahim Damlaj and Igor Molybog and Igor Tufanov and Ilias Leontiadis and Irina-Elena Veliche and Itai Gat and Jake Weissman and James Geboski and James Kohli and Janice Lam and Japhet Asher and Jean-Baptiste Gaya and Jeff Marcus and Jeff Tang and Jennifer Chan and Jenny Zhen and Jeremy Reizenstein and Jeremy Teboul and Jessica Zhong and Jian Jin and Jingyi Yang and Joe Cummings and Jon Carvill and Jon Shepard and Jonathan McPhie and Jonathan Torres and Josh Ginsburg and Junjie Wang and Kai Wu and Kam Hou U and Karan Saxena and Kartikay Khandelwal and Katayoun Zand and Kathy Matosich and Kaushik Veeraraghavan and Kelly Michelena and Keqian Li and Kiran Jagadeesh and Kun Huang and Kunal Chawla and Kyle Huang and Lailin Chen and Lakshya Garg and Lavender A and Leandro Silva and Lee Bell and Lei Zhang and Liangpeng Guo and Licheng Yu and Liron Moshkovich and Luca Wehrstedt and Madian Khabsa and Manav Avalani and Manish Bhatt and Martynas Mankus and Matan Hasson and Matthew Lennie and Matthias Reso and Maxim Groshev and Maxim Naumov and Maya Lathi and Meghan Keneally and Miao Liu and Michael L. Seltzer and Michal Valko and Michelle Restrepo and Mihir Patel and Mik Vyatskov and Mikayel Samvelyan and Mike Clark and Mike Macey and Mike Wang and Miquel Jubert Hermoso and Mo Metanat and Mohammad Rastegari and Munish Bansal and Nandhini Santhanam and Natascha Parks and Natasha White and Navyata Bawa and Nayan Singhal and Nick Egebo and Nicolas Usunier and Nikhil Mehta and Nikolay Pavlovich Laptev and Ning Dong and Norman Cheng and Oleg Chernoguz and Olivia Hart and Omkar Salpekar and Ozlem Kalinli and Parkin Kent and Parth Parekh and Paul Saab and Pavan Balaji and Pedro Rittner and Philip Bontrager and Pierre Roux and Piotr Dollar and Polina Zvyagina and Prashant Ratanchandani and Pritish Yuvraj and Qian Liang and Rachad Alao and Rachel Rodriguez and Rafi Ayub and Raghotham Murthy and Raghu Nayani and Rahul Mitra and Rangaprabhu Parthasarathy and Raymond Li and Rebekkah Hogan and Robin Battey and Rocky Wang and Russ Howes and Ruty Rinott and Sachin Mehta and Sachin Siby and Sai Jayesh Bondu and Samyak Datta and Sara Chugh and Sara Hunt and Sargun Dhillon and Sasha Sidorov and Satadru Pan and Saurabh Mahajan and Saurabh Verma and Seiji Yamamoto and Sharadh Ramaswamy and Shaun Lindsay and Shaun Lindsay and Sheng Feng and Shenghao Lin and Shengxin Cindy Zha and Shishir Patil and Shiva Shankar and Shuqiang Zhang and Shuqiang Zhang and Sinong Wang and Sneha Agarwal and Soji Sajuyigbe and Soumith Chintala and Stephanie Max and Stephen Chen and Steve Kehoe and Steve Satterfield and Sudarshan Govindaprasad and Sumit Gupta and Summer Deng and Sungmin Cho and Sunny Virk and Suraj Subramanian and Sy Choudhury and Sydney Goldman and Tal Remez and Tamar Glaser and Tamara Best and Thilo Koehler and Thomas Robinson and Tianhe Li and Tianjun Zhang and Tim Matthews and Timothy Chou and Tzook Shaked and Varun Vontimitta and Victoria Ajayi and Victoria Montanez and Vijai Mohan and Vinay Satish Kumar and Vishal Mangla and Vlad Ionescu and Vlad Poenaru and Vlad Tiberiu Mihailescu and Vladimir Ivanov and Wei Li and Wenchen Wang and Wenwen Jiang and Wes Bouaziz and Will Constable and Xiaocheng Tang and Xiaojian Wu and Xiaolan Wang and Xilun Wu and Xinbo Gao and Yaniv Kleinman and Yanjun Chen and Ye Hu and Ye Jia and Ye Qi and Yenda Li and Yilin Zhang and Ying Zhang and Yossi Adi and Youngjin Nam and Yu and Wang and Yu Zhao and Yuchen Hao and Yundi Qian and Yunlu Li and Yuzi He and Zach Rait and Zachary DeVito and Zef Rosnbrick and Zhaoduo Wen and Zhenyu Yang and Zhiwei Zhao and Zhiyu Ma},
      year={2024},
      eprint={2407.21783},
      archivePrefix={arXiv},
      primaryClass={cs.AI},
      url={https://arxiv.org/abs/2407.21783}, 
}

@misc{qwen2025qwen25technicalreport,
      title={Qwen2.5 Technical Report}, 
      author={{Qwen Team} and An Yang and Baosong Yang and Beichen Zhang and Binyuan Hui and Bo Zheng and Bowen Yu and Chengyuan Li and Dayiheng Liu and Fei Huang and Haoran Wei and Huan Lin and Jian Yang and Jianhong Tu and Jianwei Zhang and Jianxin Yang and Jiaxi Yang and Jingren Zhou and Junyang Lin and Kai Dang and Keming Lu and Keqin Bao and Kexin Yang and Le Yu and Mei Li and Mingfeng Xue and Pei Zhang and Qin Zhu and Rui Men and Runji Lin and Tianhao Li and Tianyi Tang and Tingyu Xia and Xingzhang Ren and Xuancheng Ren and Yang Fan and Yang Su and Yichang Zhang and Yu Wan and Yuqiong Liu and Zeyu Cui and Zhenru Zhang and Zihan Qiu},
      year={2025},
      eprint={2412.15115},
      archivePrefix={arXiv},
      primaryClass={cs.CL},
      url={https://arxiv.org/abs/2412.15115}, 
}

@article{team2026gemma,
  title={Gemma 4 technical report},
  author={Team, Gemma and Abd, Sherif El and Aggarwal, Vaibhav and Algayres, Robin and Andreev, Alek and Bachem, Olivier and Ballantyne, Ian and Brick, Cormac and C{\u{a}}rbune, Victor and Casbon, Michelle and others},
  journal={arXiv preprint arXiv:2607.02770},
  year={2026}
}

@misc{vera2025embeddinggemmapowerfullightweighttext,
      title={EmbeddingGemma: Powerful and Lightweight Text Representations}, 
      author={Henrique Schechter Vera and Sahil Dua and Biao Zhang and Daniel Salz and Ryan Mullins and Sindhu Raghuram Panyam and Sara Smoot and Iftekhar Naim and Joe Zou and Feiyang Chen and Daniel Cer and Alice Lisak and Min Choi and Lucas Gonzalez and Omar Sanseviero and Glenn Cameron and Ian Ballantyne and Kat Black and Kaifeng Chen and Weiyi Wang and Zhe Li and Gus Martins and Jinhyuk Lee and Mark Sherwood and Juyeong Ji and Renjie Wu and Jingxiao Zheng and Jyotinder Singh and Abheesht Sharma and Divyashree Sreepathihalli and Aashi Jain and Adham Elarabawy and AJ Co and Andreas Doumanoglou and Babak Samari and Ben Hora and Brian Potetz and Dahun Kim and Enrique Alfonseca and Fedor Moiseev and Feng Han and Frank Palma Gomez and Gustavo Hernández Ábrego and Hesen Zhang and Hui Hui and Jay Han and Karan Gill and Ke Chen and Koert Chen and Madhuri Shanbhogue and Michael Boratko and Paul Suganthan and Sai Meher Karthik Duddu and Sandeep Mariserla and Setareh Ariafar and Shanfeng Zhang and Shijie Zhang and Simon Baumgartner and Sonam Goenka and Steve Qiu and Tanmaya Dabral and Trevor Walker and Vikram Rao and Waleed Khawaja and Wenlei Zhou and Xiaoqi Ren and Ye Xia and Yichang Chen and Yi-Ting Chen and Zhe Dong and Zhongli Ding and Francesco Visin and Gaël Liu and Jiageng Zhang and Kathleen Kenealy and Michelle Casbon and Ravin Kumar and Thomas Mesnard and Zach Gleicher and Cormac Brick and Olivier Lacombe and Adam Roberts and Qin Yin and Yunhsuan Sung and Raphael Hoffmann and Tris Warkentin and Armand Joulin and Tom Duerig and Mojtaba Seyedhosseini},
      year={2025},
      eprint={2509.20354},
      archivePrefix={arXiv},
      primaryClass={cs.CL},
      url={https://arxiv.org/abs/2509.20354}, 
}

@inproceedings{marecek-etal-2025-evaluation,
  title={Evaluation of Generated Poetry},
  author={Mare{\v{c}}ek, David and Motal{\'\i}k Hodkov{\'a}, Kate{\v{r}}ina and Musil, Tom{\'a}{\v{s}} and Rosa, Rudolf},
  booktitle={Proceedings of the 5th Workshop on Evaluation and Comparison of NLP Systems},
  pages={109--118},
  year={2025},
  address={Mumbai, India},
  publisher={Association for Computational Linguistics},
  url={https://aclanthology.org/2025.eval4nlp-1.9/}
}

@inproceedings{lau-etal-2018-deep,
  title={Deep-speare: A Joint Neural Model of Poetic Language, Meter and Rhyme},
  author={Lau, Jey Han and Cohn, Trevor and Baldwin, Timothy and Brooke, Julian and Hammond, Adam},
  booktitle={Proceedings of the 56th Annual Meeting of the Association for Computational Linguistics (Volume 1: Long Papers)},
  pages={1948--1958},
  year={2018},
  address={Melbourne, Australia},
  publisher={Association for Computational Linguistics}
}

@inproceedings{zugarini2021generate,
  title={Generate and Revise: Reinforcement Learning in Neural Poetry},
  author={Zugarini, Andrea and Pasqualini, Luca and Melacci, Stefano and Maggini, Marco},
  booktitle={2021 International Joint Conference on Neural Networks (IJCNN)},
  year={2021},
  publisher={IEEE}
}

@article{liang2024controllable,
  title={Controllable Text Generation for Large Language Models: A Survey},
  author={Liang, Xun and Wang, Hanyu and Wang, Yezhaohui and Song, Shichao and Yang, Jiawei and Niu, Simin and Hu, Jie and Liu, Dan and Yao, Shunyu and Xiong, Feiyu and Li, Zhiyu},
  journal={arXiv preprint arXiv:2408.12599},
  year={2024}
}

@article{zhao2026cciv,
  title={{CCiV}: A Benchmark for Structure, Rhythm and Quality in {LLM}-Generated {C}hinese {C}i Poetry},
  author={Zhao, Shangqing and Ren, Yupei and Zhou, Yuhao and Bai, Xiaopeng and Lan, Man},
  journal={arXiv preprint arXiv:2602.14081},
  year={2026}
}

@techreport{anthropic2026sonnet5,
  title       = {System Card: Claude Sonnet 5},
  author      = {{Anthropic}},
  institution = {Anthropic},
  year        = {2026},
  month       = jun,
  url         = {https://assets.claude.com/283ef97c476cf442c91d9a37d5b214242a55bb92.pdf}
}

\appendix
\clearpage
\onecolumn

\clearpage
\section{Distributional Metrics}
\label{app:distributional-metrics}

This appendix gives the formal definitions of the distributional measures
summarized in \S\ref{sec:diversity-metrics}. Throughout, $O$ denotes a set of generated poems and $\mathcal{G}_n(O)$ the
multiset of its $n$-grams. Poems are tokenized and normalized for Persian
using \texttt{Hazm}\footnote{\url{https://github.com/roshan-research/hazm}}
before $n$-gram extraction, so that the same word-boundary and
normalization conventions apply to Distinct-$n$, Novelty-$n$, and the
reference corpus $R$ against which Novelty-$n$ is computed.
\paragraph{Distinct-$n$.}
Lexical diversity is the proportion of unique $n$-grams among all $n$-grams
in $O$:
\begin{equation}
\label{eq:distinct}
\mathrm{Distinct}\text{-}n(O) =
\frac{\bigl|\mathrm{unique}\,\mathcal{G}_n(O)\bigr|}
     {\bigl|\mathcal{G}_n(O)\bigr|}.
\end{equation}
The measure is computed over the pooled poems of a given (model, strategy)
condition within a form, so that it reflects variation across independent
generations rather than within a single poem.

\paragraph{Novelty-$n$.}
Novelty counts $n$-gram tokens in $O$ that do not occur in a reference
corpus $R$, rescaled by the total number of generated tokens rather than by
the number of $n$-gram types:
\begin{equation}
\label{eq:novelty}
\mathrm{Novelty}\text{-}n(O) =
\frac{\bigl|\{\, g \in \mathcal{G}_n(O) \;:\; g \notin R \,\}\bigr|}
     {\bigl|\mathrm{tokens}(O)\bigr|},
\end{equation}
where $R$ is the Ganjoor corpus of classical Persian poetry. A poem assembled
entirely from phrases attested in the canon scores zero regardless of how
lexically varied it is relative to other generations, which is what
distinguishes this measure from Eq.~\ref{eq:distinct}.

\paragraph{Pairwise semantic similarity.}
For form $f$ and theme $t$, let $O_{f,t}$ be the poems generated for that
pair under a given (model, strategy) condition, let $e_i \in \mathbb{R}^d$
be the embedding of poem $i$ under \texttt{gemma-embedding-300m} \cite{vera2025embeddinggemmapowerfullightweighttext}, and let
$N = \binom{|O_{f,t}|}{2}$. Pairwise semantic similarity is the mean cosine
similarity over all pairs in the group:
\begin{equation}
\label{eq:pss}
\text{P-SS}(O_{f,t}) = \frac{1}{N}
\sum_{\substack{i,j \,\in\, O_{f,t} \\ i \,<\, j}}
\frac{e_i \cdot e_j}{\lVert e_i \rVert \, \lVert e_j \rVert}.
\end{equation}
Restricting comparison to poems sharing both form and theme ensures that the
statistic reflects how a model varies its treatment of a fixed subject,
rather than the trivial fact that poems on different subjects are
dissimilar. We compute Eq.~\ref{eq:pss} within every (form, theme) group
present in a condition and average across themes to obtain the form-level
value reported in Table~\ref{tab:automatic_metrics}.

\paragraph{Perplexity.}
For a poem with tokens $x_1,\ldots,x_N$, length-normalized perplexity under
a fixed scoring model is
\begin{equation}
\label{eq:ppl}
\mathrm{PPL}(x_{1:N}) =
\exp\!\left(-\frac{1}{N}\sum_{i=1}^{N} \log p(x_i \mid x_{<i})\right),
\end{equation}
equivalently the exponentiated Shannon surprise of the poem under that
scorer \citep{jiang2026artificial}. We score with base rather than
instruction-tuned models, since instruction tuning compresses a model's
output distribution and would make the resulting value reflect the scorer's
own tuning as much as the text being scored. Because absolute values are
not comparable across scorers, each having its own baseline entropy, only
within-scorer rankings are interpreted; Table~\ref{tab:ppl_scorers} reports
all three scorers in full.

\paragraph{Human reference poems.}
The human reference distribution consists of $1{,}024$ form-matched poems
drawn from canonical poets in the Ganjoor corpus: $256$ for Ghazal, the most
widely anthologized form, and $128$ for each of the remaining six metered
forms. Human and generated poems are scored by the same procedure, so the
perplexity comparison is unaffected by the scorer's absolute entropy. For
Distinct-$2$, the $320$ generated poems of each form are resampled $200$ times
to the size of the human set, and the mean is reported. For Novelty-$2$, each
human poem is scored against the corpus without the $1{,}024$ reference
poems, so that no poem is compared with itself. Pairwise semantic similarity
has no human counterpart, because it compares poems on the same theme and
the human poems have no theme labels. The classical poems are used under
Ganjoor's terms of use; we release our prompts, generated poems, and ratings
under CC BY 4.0 and our code under the MIT license.
Table~\ref{tab:human_ref} in \S\ref{sec:res-human} summarizes the
comparison; Table~\ref{tab:human_vs_generated_ppl} gives perplexity per
strategy, and Table~\ref{tab:human_ppl_scorers} under all three scorers.

\begin{table}[h]
\centering
\small
\begin{tabular*}{0.75\textwidth}{@{\extracolsep{\fill}} l r rrr rr @{}}
\toprule
& Human & \multicolumn{3}{c}{\textit{No exemplar}} & \multicolumn{2}{c}{\textit{Exemplar}} \\
\cmidrule(lr){2-2} \cmidrule(lr){3-5} \cmidrule(lr){6-7}
Form & PPL & ZS & Instr & CoT & 1-Sh & Compl \\
\midrule
Ghazal   & 37.7  & 24.5 & 21.1 & 25.4 & \textbf{28.1}  & 23.4 \\
Qasida   & 39.9  & 20.8 & 19.2 & \textbf{23.8} & \textbf{23.8}  & 21.8 \\
Masnavi  & 48.5  & 30.4 & 28.5 & 28.1 & \textbf{32.0}  & 26.5 \\
Qit'a    & 88.0  & 36.8 & 33.6 & \textbf{38.2} & 36.6  & 32.3 \\
Ruba'i   & 70.8  & 48.7 & 48.4 & \textbf{62.0} & \textbf{62.0}  & 48.9 \\
Do-bayti & 105.4 & 54.3 & 49.8 & 54.3 & \textbf{62.4}  & 35.7 \\
Tak-bayt & 230.0 & 94.6 & 95.7 & 96.5 & \textbf{108.9} & 61.1 \\
\midrule
\textit{All} & \textit{88.6} & \textit{44.3} & \textit{42.3} & \textit{46.9} & \textbf{\textit{50.5}} & \textit{35.7} \\
\bottomrule
\end{tabular*}
\caption{Whole-poem perplexity under Llama-3.1-8B per form and prompting strategy, for the human reference poems and the generated poems. Human values are the mean across poets; generated values are the mean across the four generation models. \textbf{Bold} marks the highest value among the five generated strategies in each row (ties both marked). \textit{All}: mean over the seven forms; free verse has no human counterpart, so values differ from Table~\ref{tab:automatic_metrics}, which averages all eight forms.}
\label{tab:human_vs_generated_ppl}
\end{table}

\begin{table}[h]
\centering
\small
\begin{tabular*}{0.6\textwidth}{@{\extracolsep{\fill}} l c c @{}}
\toprule
Scorer & Human (mean over forms) & Generated strategies (range) \\
\midrule
Llama-3.1-8B & 88.6 & 35.7--50.5 \\
Qwen2.5-7B   & 29.4 & 21.1--23.2 \\
Gemma-3-4B   & 99.7 & 33.5--47.5 \\
\bottomrule
\end{tabular*}
\caption{Whole-poem perplexity of human reference poems and of the five generation strategies under each scorer (mean over the seven forms with human poems). Human perplexity is higher in every form under every scorer, and higher than the individual strategies in $104$ of $105$ form--strategy--scorer comparisons. Per-form values are in the released repository.}
\label{tab:human_ppl_scorers}
\end{table}

\clearpage

\section{Annotator Information}
\label{app:annotators}

The four annotators of the main analysis are Persian speakers with a strong personal interest
in Persian literature: each studied Persian literature as part of their
secondary education and has since maintained close, sustained engagement
with classical poetry, with good fluency in reading and interpreting it.

\paragraph{Recruitment and consent.} Annotators were recruited on a
voluntary basis. Participation was unpaid and free of coercion:
annotators were informed of the nature and purpose of the task before
agreeing to take part, were free to withdraw at any point without
consequence, and were given as much time as they needed to score each
poem carefully. Verbal consent to participate and to have aggregate,
anonymized results included in this paper was obtained from each
annotator before annotation began.

\paragraph{Demographics.} Annotators ranged in age from 22 to 53, with an
equal number of men and women. All annotators are Iranian and native Persian speakers.

\paragraph{Task and risk.} Annotators rated poems on the six-dimension
rubric described in \S\ref{sec:aesthetic}, using the same instructions
given to the LLM judge (Appendix~\ref{sec:appendix-prompts}), translated into a Persian-language annotation interface. The
task consisted of reading short literary texts and providing numeric
ratings; it involved no exposure to
sensitive, distressing, or personally identifying material, and posed no
foreseeable risk beyond that of ordinary reading.

\section{Robustness of Judge--Human Agreement}
\label{app:judge-robustness}

We computed $95\%$ bootstrap confidence intervals for the judge--panel
correlations of Table~\ref{tab:alignment} ($2{,}000$ resamples of the $32$
poems). The intervals exclude zero for \textsc{freshness}, \textsc{cohesion}, and
\textsc{naturalness}, and include zero for \textsc{overall},
\textsc{emotion}, and \textsc{music}. Removing any one of the four annotators
leaves this pattern unchanged: $r$ ranges from $0.43$ to $0.57$ for the three
aligned dimensions and from $0.06$ to $0.33$ for the others.

The judge's scores are lower than the panel's on every dimension. Most of
this difference is a uniform offset, which accounts for $70$--$76\%$ of the
squared judge--panel difference on \textsc{overall}, \textsc{freshness},
\textsc{emotion}, and \textsc{music}. Per-rater $z$-normalization removes the
offset and leaves every correlation unchanged.

Table~\ref{tab:fifth-annotator} adds ratings from a fifth annotator. Human
reliability and judge--panel correlations change little, and the conclusions
of \S\ref{sec:res-judge} are the same. We omit $r_{\text{dis}}$ here because
for \textsc{freshness} it would exceed $1$.

\begin{table}[h]
\centering
\small
\begin{tabular*}{0.6\textwidth}{@{\extracolsep{\fill}} l cc cc @{}}
\toprule
& \multicolumn{2}{c}{Human ICC$_{(A,k)}$} & \multicolumn{2}{c}{Judge--panel $r$} \\
\cmidrule(lr){2-3} \cmidrule(lr){4-5}
Dimension & $4$ ann. & $5$ ann. & $4$ ann. & $5$ ann. \\
\midrule
Overall     & 0.61 & 0.68 & 0.17 & 0.22 \\
Freshness   & 0.43 & 0.37 & 0.53 & 0.60 \\
Emotion     & 0.37 & 0.44 & 0.16 & 0.13 \\
Cohesion    & 0.58 & 0.65 & 0.50 & 0.47 \\
Naturalness & 0.56 & 0.59 & 0.49 & 0.50 \\
Music       & 0.66 & 0.69 & 0.28 & 0.27 \\
\bottomrule
\end{tabular*}
\caption{Human reliability and judge--panel Pearson correlation with the four annotators of the main analysis and with a fifth annotator added.}
\label{tab:fifth-annotator}
\end{table}

\section{Reliability-Corrected Correlation}
\label{app:disattenuation}

An observed correlation between two imperfectly reliable instruments is
mechanically attenuated below the correlation between their underlying true
scores. Because both instruments in our comparison are noisy, the human
panel more so than the judge, a raw correlation conflates two distinct
failure modes: a judge that does not track the construct, and a judge that
tracks it about as closely as the noise in both instruments permits. We
therefore report the disattenuated correlation
\begin{equation}
\label{eq:disattenuation}
r_{\mathrm{dis}} = \frac{r}
{\sqrt{\mathrm{ICC}_{\mathrm{human}}\cdot \mathrm{ICC}_{\mathrm{LLM}}}},
\end{equation}
using the ICC$_{(A,k)}$ values and alongside the raw values in
Table~\ref{tab:alignment}. Eq.~\ref{eq:disattenuation}
estimates the correlation that would be observed if both instruments were
perfectly reliable.

Two cautions apply. With $n=32$ and moderate reliabilities the estimate is
noisy and can in principle exceed $1$, so we treat it as an exploratory upper
bound and not as a point estimate. And the correction is informative only
where low reliability is the plausible explanation for a weak raw
correlation: for \textsc{music}, which has the highest human agreement in
our data, disattenuation leaves alignment modest ($r_{\mathrm{dis}}=0.39$),
which rules out unreliable ground truth as the reason and points instead to
a genuine divergence between the judge and our annotators on that dimension.

\clearpage

\begin{table*}[t]
\centering
\small
\begin{tabular*}{0.8\textwidth}{@{\extracolsep{\fill}} ll ccc @{}}
\toprule
Model & Strategy & PPL-Llama & PPL-Qwen & PPL-Gemma \\
\midrule
\multirow{5}{*}{GPT-5.4} & Zero-shot & \mSD{37.0}{14.9} & \mSD{20.2}{6.6} & \mSD{33.2}{12.6} \\
 & Instruction & \mSD{38.5}{19.0} & \mSD{20.7}{7.8} & \mSD{34.6}{19.0} \\
 & CoT & \mSDu{40.7}{18.5} & \mSD{20.4}{6.2} & \mSDu{36.9}{15.7} \\
 & One-shot$^\dagger$ & \mSDb{47.7}{27.4} & \mSDu{22.3}{8.3} & \mSDb{47.8}{35.1} \\
 & Completion$^\dagger$ & \mSD{34.5}{13.2} & \mSDb{23.5}{11.1} & \mSD{36.4}{18.1} \\
\midrule
\multirow{5}{*}{Gemini-3.5-Flash} & Zero-shot & \mSD{42.5}{23.5} & \mSD{24.5}{11.6} & \mSD{37.8}{24.0} \\
 & Instruction & \mSDu{49.7}{41.8} & \mSD{24.3}{9.6} & \mSD{42.6}{36.3} \\
 & CoT & \mSD{48.9}{27.6} & \mSDb{25.3}{9.0} & \mSDu{43.8}{28.6} \\
 & One-shot$^\dagger$ & \mSDb{51.8}{36.1} & \mSD{24.4}{8.3} & \mSDb{48.3}{43.8} \\
 & Completion$^\dagger$ & \mSD{35.2}{14.3} & \mSDu{24.6}{9.1} & \mSD{31.0}{11.3} \\
\midrule
\multirow{5}{*}{DeepSeek-v4-Flash} & Zero-shot & \mSDu{53.5}{36.1} & \mSDu{22.5}{8.6} & \mSDb{50.4}{42.3} \\
 & Instruction & \mSD{41.2}{27.6} & \mSD{19.9}{9.2} & \mSD{41.9}{33.8} \\
 & CoT & \mSD{48.9}{29.8} & \mSD{22.0}{8.3} & \mSD{45.7}{30.6} \\
 & One-shot$^\dagger$ & \mSDb{54.7}{36.2} & \mSDb{23.2}{9.4} & \mSDu{49.7}{35.1} \\
 & Completion$^\dagger$ & \mSD{38.8}{18.0} & \mSD{22.4}{8.8} & \mSD{35.0}{14.2} \\
\midrule
\multirow{5}{*}{Gemma-4-26B} & Zero-shot & \mSD{34.3}{25.4} & \mSD{16.3}{6.3} & \mSD{29.3}{22.4} \\
 & Instruction & \mSD{29.6}{16.7} & \mSD{15.4}{6.3} & \mSD{24.7}{14.3} \\
 & CoT & \mSDb{37.5}{29.6} & \mSDu{17.3}{10.4} & \mSDb{32.0}{24.1} \\
 & One-shot$^\dagger$ & \mSDu{34.6}{19.5} & \mSDb{17.4}{7.0} & \mSDu{30.6}{17.5} \\
 & Completion$^\dagger$ & \mSD{26.2}{13.8} & \mSD{16.9}{7.9} & \mSD{23.5}{13.7} \\
\midrule
\multirow{5}{*}{\textit{All models}} & \textit{Zero-shot} & \mSD{41.8}{25.9} & \mSD{20.9}{8.7} & \mSD{37.7}{27.3} \\
 & \textit{Instruction} & \mSD{39.8}{27.6} & \mSD{20.1}{8.6} & \mSD{35.9}{27.2} \\
 & \textit{CoT} & \mSDu{44.0}{25.9} & \mSD{21.3}{8.7} & \mSDu{39.6}{24.8} \\
 & \textit{One-shot} & \mSDb{47.2}{30.1} & \mSDu{21.8}{8.3} & \mSDb{44.1}{33.5} \\
 & \textit{Completion} & \mSD{33.7}{15.0} & \mSDb{21.8}{9.3} & \mSD{31.5}{14.7} \\
\bottomrule
\end{tabular*}
\caption{Whole-poem perplexity per model and prompting strategy under three different scorer LMs (mean (SD) across the eight forms). \textbf{Bold}/\underline{underline} mark the best/second-best strategy within each model, per scorer column, i.e., the highest perplexity. $^\dagger$: strategy conditioned on a human-authored exemplar. Higher perplexity indicates less predictable language; we interpret it relative to the human reference (Table~\ref{tab:human_ref}), not as better in itself. Absolute values are not comparable across scorer columns, since each LM has its own baseline entropy; only within-column rankings are meaningful. Llama and Gemma agree closely on which strategy scores highest (Spearman rank correlation $0.7$--$1.0$ across all four models), but Qwen's ranking disagrees sharply with Llama's for Gemini-3.5-Flash ($\rho=-0.6$) and GPT-5.4 ($\rho=-0.1$). Conclusions drawn from a single perplexity scorer should therefore be treated with caution.}
\label{tab:ppl_scorers}
\end{table*}

\clearpage

\begin{table*}[t]
\centering
\fontsize{8.5pt}{10pt}\selectfont

\setlength{\tabcolsep}{3pt}
\setlength{\extrarowheight}{2pt}
\renewcommand{\arraystretch}{1.08}
\setlength{\arrayrulewidth}{0.4pt}

\renewcommand{\tabularxcolumn}[1]{m{#1}}

\begin{tabularx}{\textwidth}{@{}|
  >{\centering\arraybackslash}m{0.075\textwidth}
  |
  >{\raggedright\arraybackslash}X
  |
  >{\raggedright\arraybackslash}m{0.20\textwidth}
  |
  >{\raggedright\arraybackslash}m{0.27\textwidth}
  |
  >{\centering\arraybackslash}m{0.095\textwidth}
|@{}}

\hline

{\centering\bfseries Poetic form\par}
&
{\centering\bfseries Structural characteristics\par}
&
{\centering\bfseries Themes\par}
&
{\centering\bfseries Meter\par}
&
{\centering\bfseries Requested length\par}
\\

\hline

Ghazal
&
\begin{justify}
A monorhyme form in which both hemistichs of the opening couplet
rhyme, while the second hemistich of each subsequent couplet follows
the same rhyme.
\end{justify}
&
\tablebullet{Love and Longing}
\tablebullet{Mysticism and Spirituality}
\tablebullet{Grief and Sorrow}
\tablebullet{Description of the Beloved}
&
\small{\FR{فعلاتن فعلاتن فعلاتن فعلن}}
\newline
\translit{(faʿalātun faʿalātun faʿalātun faʿalan)}
\par\vspace{2pt}
\small{\FR{مفاعلن فعلاتن مفاعلن فعلن}}
\newline
\translit{(mafāʿilun faʿalātun mafāʿilun faʿalan)}
&
5-7
\par
8-10
\\

\hline

Qasida
&
\begin{justify}
A relatively long monorhyme poem following the same basic rhyme
organization as the ghazal.
\end{justify}
&
\tablebullet{Description of Nature and Seasons}
\tablebullet{Moral Advice and Ethics}
\tablebullet{Praise and Admiration}
\tablebullet{Critique of Social Conditions}
&
\small{\FR{مفاعلن فعلاتن مفاعلن فعلن}}
\newline
\translit{(mafāʿilun faʿalātun mafāʿilun faʿalan)}
\par\vspace{2pt}
\small{\FR{فعلاتن مفاعلن فعلن}}
\newline
\translit{(faʿalātun mafāʿilun faʿalan)}
&
20-25
\par
25-30
\\

\hline

Masnavi
&
\begin{justify}
A couplet-based form in which every couplet has an independent
rhyme.
\end{justify}
&
\tablebullet{Romantic Narrative}
\tablebullet{Moral Tale}
\tablebullet{Epic Narrative}
\tablebullet{Mystical Teachings and Concepts}
&
\small{\FR{فعولن فعولن فعولن فعل}}
\newline
\translit{(faʿūlun faʿūlun faʿūlun faʿal)}
\par\vspace{2pt}
\small{\FR{فاعلاتن فاعلاتن فاعلن}}
\newline
\translit{(fāʿilātun fāʿilātun fāʿilun)}
&
2-12
\par
12-22
\\

\hline

Rubai
&
\begin{justify}
A two-couplet poem in which hemistichs 1, 2, and 4 rhyme,
while the rhyme in hemistich 3 is optional.
\end{justify}
&
\tablebullet{Love and Passion}
\tablebullet{Philosophy and Existence}
\tablebullet{Death and Transience}
\tablebullet{Mystical Themes}
&
\small{\FR{مفعول مفاعیل مفاعیل فعل}}
\newline
\translit{(mafʿūlu mafāʿīlu mafāʿīlu faʿal)}
&
2
\\

\hline

Do-bayti
&
\begin{justify}
A two-couplet poem with a rhyme organization similar to the rubai,
but distinguished by its characteristic Hazaj meter.
\end{justify}
&
\tablebullet{Love and Longing}
\tablebullet{The Beloved's Unfaithfulness and Cruelty}
\tablebullet{Joy and Celebration}
\tablebullet{Mystical Themes}
&
\small{\FR{مفاعیلن مفاعیلن فعولن}}
\newline
\translit{(mafāʿīlun mafāʿīlun faʿūlun)}
&
2
\\

\hline

She'r-e Now
&
\begin{justify}
Modern Persian poetry, including Nimaic and free-verse forms,
without a mandatory classical rhyme scheme or quantitative meter.
\end{justify}
&
\tablebullet{Love and Longing}
\tablebullet{Social Problems}
\tablebullet{The Beloved's Unfaithfulness and Cruelty}
\tablebullet{Mysticism and Spirituality}
&
No fixed classical meter
&
3-6
\par
7-10
\par
11-14
\par
15-18
\\

\hline

Qit'a
&
\begin{justify}
A classical form in which only the second hemistichs of the
couplets share the same rhyme. Unlike the ghazal, its opening
couplet is not fully rhymed.
\end{justify}
&
\tablebullet{Moral Advice and Ethics}
\tablebullet{Friendship and Loyalty}
\tablebullet{Moral Tale}
\tablebullet{Debate and Epistolary Writing}
&
\small{\FR{مفعول فاعلات مفاعیل فاعلن}}
\newline
\translit{(mafʿūlu fāʿilātu mafāʿīlu fāʿilun)}
\par\vspace{2pt}
\small{\FR{مفاعلن فعلاتن مفاعلن فعلن}}
\newline
\translit{(mafāʿilun faʿalātun mafāʿilun faʿalan)}
&
2-6
\par
7-11
\\

\hline

Tak-bayt
&
\begin{justify}
A self-contained single couplet whose two hemistichs may or may
not rhyme.
\end{justify}
&
\tablebullet{Love and Longing}
\tablebullet{Mysticism and Spirituality}
\tablebullet{Description of Nature and Seasons}
\tablebullet{Critique of Social Conditions}
&
\small{\FR{فعلاتن فعلاتن فعلاتن فعلن}}
\newline
\translit{(faʿalātun faʿalātun faʿalātun faʿalan)}
\par\vspace{2pt}
\small{\FR{مفاعلن فعلاتن مفاعلن فعلن}}
\newline
\translit{(mafāʿilun faʿalātun mafāʿilun faʿalan)}
\par\vspace{2pt}
\small{\FR{مفاعیلن مفاعیلن فعولن}}
\newline
\translit{(mafāʿīlun mafāʿīlun faʿūlun)}
\par\vspace{2pt}
\small{\FR{فعلاتن مفاعلن فعلن}}
\newline
\translit{(faʿalātun mafāʿilun faʿalan)}
&
1
\\

\hline
\end{tabularx}

\caption{
Persian poetic forms, themes, and generation constraints used in the
experiments. Classical meters are presented in both Persian prosodic
notation and Latin transliteration. Requested lengths are reported in
couplets for all forms except modern poetry, for which they are reported
in lines.
}
\label{tab:poetic-forms}

\end{table*}

\clearpage

\begin{table*}[t]
\centering
\fontsize{6.1pt}{8.5pt}\selectfont

\setlength{\tabcolsep}{5pt}
\setlength{\extrarowheight}{3pt}
\renewcommand{\arraystretch}{1.00}
\setlength{\arrayrulewidth}{0.4pt}

\begin{tabular}{@{}|
  p{0.5\textwidth}
  |
  p{0.4375\textwidth}
|@{}}

\hline

\begin{minipage}[t]{\linewidth}
\vspace{2pt}

\begin{poemblock}{Qasida}

\poemcouplet{سفر به سوی بقا ساز و دل ز دهر بکن}{مبند دل به سرایی چنین دو درّ و دو رنگ}

\poemcouplet{جهان که مهد جفا شد، تو مهد مهر بساز}{مباش در پی جاه و مباش در پی جنگ}

\poemcouplet{به دوش بار گناهان کشی و می‌پویی}{سبک‌سفر شو و بگذر از این مسیر تنگ}

\poemcouplet{اگر به تخت نشینی وگر به خاک افتی}{سرای آخرتت هست تیره مهد و لنگ}

\poemcouplet{فریب جادوی دنیا مخور که این غدّار}{هزار رنگ نماید به هر زمان و درنگ}

\poemcouplet{به نان خشک قناعت بساز و شاکر باش}{که طعمه‌ی دگران است نام و نال و تفنگ}

\poemcouplet{مکن به خلق جفا و به روی کس مخراش}{که چرخ می‌شکند عاقبت سرت به سنگ}

\poemcouplet{بر این سرای سپنجی مکن تو ناز و طرب}{که مرگ می‌رسد ناگه چو شیر تیزآهنگ}

\poemcouplet{بشوی دست ز کبر و حسد که این دو بلا}{به جان پاک دراندازند شعله‌های شرنگ}

\poemcouplet{زدای زنگار از آینه‌ی دل تاریک}{دلی که تیره شد از کینه، چون شود بی‌زنگ؟}

\poemcouplet{کجا شدند سلاطین و جباران زمین؟}{نه نام رستم دستان بجا و نه هوشنگ}

\poemcouplet{به زیر خاک بخفتند و بی‌نشان گشتند}{نه طبل ماند و نه غوغا و نی صدای چنگ}

\poemcouplet{بیا و دانه‌ی نیکی بکار در دل و جان}{که خیر ماند و باقی زمانه است و فرنگ}

\poemcouplet{به علم کوش و به تقوی که آدمی را باز}{همین دو بال رساند به عرش، بی‌الدنگ}

\poemcouplet{مکن شکایت از این روزگار و تلخی او}{که نیش نوش شود گر به صبر کوشی و چنگ}

\poemcouplet{چو رود جاری شو در مسیر بندگی‌اش}{مباش همچو یکی آب ایستاده و منگ}

\poemcouplet{جمال عقل بپرور که جسم خاکی را}{به باد مرگ سپارند زشت یا با رنگ}

\poemcouplet{به جز روان منور که پر کشد مینو}{دگر چه مانده به گیتی ز شاه و از سرهنگ؟}

\poemcouplet{عنان نفس نگه دار و نیک‌بخت بزای}{که مرد راه نلرزد به وقت عرصه‌ی تنگ}

\poemcouplet{به هوش باش که فرصت چو ابر می‌گذرد}{مده به باد هوی روزگار بی‌پرسنگ}

\poemcouplet{گرت به دست روان شد کلید گنج سخن}{در امید گشا بر رخ دل دلتنگ}

\end{poemblock}

\poemseparator

\begin{poemblock}{Masnavi}

\poemcouplet{یک شبی درویش دانایی شنید}{کودکی از بهر نانی می‌دوید}

\poemcouplet{کودک بی‌چاره با صد سوز و آه}{ناله می‌کرد و همی‌گفت ای اله}

\poemcouplet{نان من گم شد در این تاریک‌شب}{جان من از بهر نانی شد به لب}

\poemcouplet{مرد دانا دست کودک را گرفت}{در ضمیرش رفت غوغای شگفت}

\poemcouplet{قرص نانی داد و گفتا گریه بس}{حق تماشا می‌کند در هر نفس}

\poemcouplet{هر که راه بخشش و یاری گزید}{نور یزدان را درون خویش دید}

\poemcouplet{بهر نانی در جهان شیون مکن}{تکیه بر بخشندگی حق بکن}

\end{poemblock}

\poemseparator

\begin{poemblock}{Qit'a}

\poemcouplet{به چنگ باد سپردم پیام سوزانم}{که رو به سوی نگارم ببر در این شب تار}

\poemcouplet{بگو که بی تو مرا طاقت صبوری نیست}{شدم ز محنت هجران تو ضعیف و نزار}

\poemcouplet{جواب داد نسیمت به نامه‌ای پنهان:}{مبر امید ز وصلم در این غم دشوار}

\poemcouplet{که دست عهد و وفا سرخط نجات ماست}{مخور ملال و به پایان رسان شب انتظار}

\end{poemblock}
\vspace{2pt}
\end{minipage}

&

\begin{minipage}[t]{\linewidth}
\vspace{2pt}

\begin{poemblock}{Ghazal}

\poemcouplet{دوش در صومعه بودم ز جهان وارسته}{دل ز غوغای زمین و من و ما بگسسته}

\poemcouplet{نور جان جلوه‌کنان آمد و آیینه شدم}{رسته از بند تن و غرق تماشا نشسته}

\poemcouplet{جرعه‌ای باده کشیدم ز خمستان شهود}{تا ابد گشتم از این ساغر باقی مسته}

\poemcouplet{پرده برداشته شد از رخ معشوق ازل}{دیده بگشودم و دیدم همه بندم جسته}

\poemcouplet{عقل می‌خواست که زنجیر ز پایم نکشد}{عشق آمد، گره واهمه‌ها بگسسته}

\poemcouplet{سال‌ها در طلب کعبه‌ی دل مست بودم}{تا در این دایره آخر به صفا پیوسته}

\end{poemblock}

\poemseparator

\begin{poemblock}{Rubai}

\poemcouplet{در دایره‌ی دهر که نامش هستی‌ست}{مستی همه ز باده‌ی بی‌دستی‌ست}

\poemcouplet{رفتیم و ندانست کسی راز جهان}{کاین آمدن و شدن ز چه‌رو پیوستی‌ست}

\end{poemblock}

\poemseparator

\begin{poemblock}{Do-bayti}

\poemcouplet{بیا تا دست افشانیم و شادان}{بکوبیم از طرب پا در بهاران}

\poemcouplet{بشوییم از دل خود گرد غم را}{چو رقص قطره‌ها بر روی باران}

\end{poemblock}

\poemseparator

\begin{poemblock}{She'r-e Now}

\poemline{در سردابه‌ی سرد نگاهت}

\poemline{قندیل‌های بی‌تفاوتی آویخته است}

\poemline{دست‌های تمنای مرا دیدی}

\poemline{و چشمانت را به تاریکی دوزخ سپردی}

\poemline{من در التهاب فصل‌ها سوختم}

\poemline{اما تو سنگ‌فرش‌های خیابان را}

\poemline{به لرزش شیشه‌ای قلبم ترجیح دادی}

\poemline{چگونه می‌توان در آینه نگریست}

\poemline{وقتی طنین صدای سنگینت}

\poemline{شکستن شاخه‌های جوان را جشن می‌گیرد؟}

\poemline{آه، ای تندیس بی‌نبض باران‌ندیده}

\poemline{تو حتی به سایه‌ی خودت هم}

\poemline{وفادار نخواهی ماند}

\end{poemblock}

\poemseparator

\begin{poemblock}{Tak-bayt}

\poemcouplet{به گوش کرشده‌ی این کسان چه می‌خوانی؟}
             {که شرح درد وطن با رجال، نتوان گفت}

\end{poemblock}

\vspace{2pt}
\end{minipage}

\\
\hline

\end{tabular}

\caption{Example generated poems, one per form.
In each couplet the first hemistich is on the right.}

\label{tab:poem-examples}

\end{table*}
\clearpage

\section{English Translations of the Prompt Templates}
\label{sec:appendix-prompts}

Figures~\ref{fig:prompt-zero-shot}--\ref{fig:prompt-completion}
present the English translations of the five prompt templates used in
the experiments. Placeholder fields enclosed in braces are populated
programmatically for each poetic form, theme, meter, and length condition.

\setcounter{figure}{0}
\renewcommand{\thefigure}{\thesection.\arabic{figure}}

\begin{tcolorbox}[promptframe]
{\Large\bfseries
Translated Prompt 1: Zero-Shot Persian Poetry Generation
}

\promptsectionhead{System Prompt:}

\textbf{For classical forms:}
You are a highly skilled Persian poet. Based on the given poetic form,
theme, and specifications, compose an original and fresh poem.

\textbf{For modern poetry:}
You are an innovative Persian poet. Based on the given theme and
specifications, compose a new and fresh poem.

\promptsectionhead{User Prompt:}

Compose a \promptplaceholder{poetic form} with the following specifications:

\begin{promptitemize}
  \item \textbf{Theme:} \promptplaceholder{theme}
  \item \textbf{Poetic form:} \promptplaceholder{poetic form}
  \item \textbf{Meter:} \promptplaceholder{meter}
  \item \textbf{Length:} exactly between
        \promptplaceholder{length low} and
        \promptplaceholder{length high} couplets
\end{promptitemize}

\begin{tcolorbox}[
  promptgreenblock,
  title={Form-Dependent Adaptation}
]
\begin{promptitemize}
  \item For a \textbf{rubai} or \textbf{dobayti},
        the length is exactly two couplets.

  \item For a \textbf{single-bayt poem},
        the output is exactly one couplet.

  \item For \textbf{modern poetry},
        meter is free and the required length is exactly between
        \promptplaceholder{length low} and
        \promptplaceholder{length high} lines.
\end{promptitemize}
\end{tcolorbox}

Compose a new and original poem,
        not a previously existing poem.
 Output only the text of the poem.
 Do not add an explanation, title, label,
        or extra formatting.

\end{tcolorbox}

\captionof{figure}{English translation of the zero-shot prompt template.}
\label{fig:prompt-zero-shot}

\clearpage

\begin{tcolorbox}[promptframe]
{\Large\bfseries
Translated Prompt 2: One-Shot
}

\promptsectionhead{System Prompt:}

You are a highly skilled Persian poet. Based on the given poetic form,
theme, and specifications, compose an original and fresh poem.

A sample poem with the same form and meter is also provided.
Use it only as a model for form, meter, and rhyme scheme,
not for theme, and do not copy it.

\promptsectionhead{User Prompt:}

The following sample has the same poetic form and meter as the requested
poem. It is provided only to demonstrate form, meter, rhyme, language,
tone, or line structure as appropriate to the selected form:

\begin{tcolorbox}[
  promptgrayblock,
  title={Example Poem}
]
\ttfamily
\promptplaceholder{example poem}
\end{tcolorbox}

Compose a \promptplaceholder{poetic form} with the following specifications:

\begin{promptitemize}
  \item \textbf{Theme:} \promptplaceholder{theme}
  \item \textbf{Poetic form:} \promptplaceholder{poetic form}
  \item \textbf{Meter:} \promptplaceholder{meter}
  \item \textbf{Length:} exactly between
        \promptplaceholder{length low} and
        \promptplaceholder{length high} couplets
\end{promptitemize}

\begin{tcolorbox}[
  promptgreenblock,
  title={Form-Dependent Adaptation}
]
\begin{promptitemize}
  \item For a \textbf{rubai} or \textbf{dobayti},
        the length is exactly two couplets.

  \item For a \textbf{single-bayt poem},
        the output is exactly one couplet.

  \item For \textbf{modern poetry},
        use the sample only as a model for language, tone, and lineation;
        meter is not mandatory and length is specified in lines.
\end{promptitemize}
\end{tcolorbox}

Compose a new and original poem,
        not a previously existing poem.
Do not copy the sample's words,
        rhyme words, refrain, or content.
Use the sample only as a structural guide.
Output only the poem text,
        without explanation, title, label, or extra formatting.

\end{tcolorbox}

\captionof{figure}{English translation of the one-shot prompt template.}
\label{fig:prompt-one-shot}

\clearpage

\begin{tcolorbox}[promptframe]
{\Large\bfseries
Translated Prompt 3: Instruction
}

\promptsectionhead{System Prompt:}

You are a highly skilled Persian poet. Based on the given poetic form,
theme, and specifications, compose an original and fresh poem.

A precise description of the form and meter is also provided through
prosodic feet and the syllabic pattern of each foot.
The poem must fully comply with these rules.

\promptsectionhead{User Prompt:}

\begin{promptitemize}
  \item \textbf{Poetic form:} \promptplaceholder{poetic form}

  \item \textbf{Structural description:}
        \promptplaceholder{form structure description}

  \item \textbf{Length:} exactly between
        \promptplaceholder{length low} and
        \promptplaceholder{length high} couplets;
        each couplet contains two hemistichs
\end{promptitemize}

\begin{tcolorbox}[
  promptgreenblock,
  title={Form-Dependent Adaptation}
]
\begin{promptitemize}
  \item For a \textbf{rubai} or \textbf{dobayti},
        the required length is exactly two couplets.

  \item For a \textbf{single-bayt poem},
        both hemistichs must follow the specified meter exactly.

  \item For \textbf{modern poetry},
        the prosodic-meter section is omitted;
        only the form description, theme,
        and required line count are supplied.
\end{promptitemize}
\end{tcolorbox}

\begin{promptitemize}
  \item \textbf{Meter:} \promptplaceholder{meter}

  \item \textbf{Feet and the syllabic pattern of each foot:}
        \promptplaceholder{feet block}

  \item In the pattern, ``---'' denotes a long syllable
        and ``U'' denotes a short syllable.

  \item \textbf{Total syllables per hemistich:}
        exactly \promptplaceholder{syllable count}

  \item Every hemistich must follow exactly the same sequence
        of feet and syllable weights.

  \item Select a suitable rhyme and refrain in accordance with
        the form and preserve them consistently throughout the poem.
\end{promptitemize}

\promptsectionhead{ }
\begin{promptitemize}
 \item \textbf{Theme:} \promptplaceholder{theme}
\end{promptitemize}

\promptsectionhead{ }

 Compose a new and original poem,
        not a previously existing poem.
 Follow the stated form, structure, meter,
        syllable count, rhyme, and refrain constraints exactly.
Output only the poem text,
        without explanation, title, label, or extra formatting.

\end{tcolorbox}

\captionof{figure}{English translation of the instruction-based prompt
template.}
\label{fig:prompt-instruction}

\clearpage

\begin{tcolorbox}[promptframe]
{\Large\bfseries
Translated Prompt 4: Chain-of-Thought
}

\promptsectionhead{System Prompt:}

You are a highly skilled Persian poet. Based on the given poetic form,
theme, and specifications, compose an original and fresh poem.

Before composing the poem, first prepare a detailed plan inside a
\texttt{<thinking>} section.

\textbf{For classical forms:} Plan the meter, rhyme and refrain, form structure,
semantic progression, and literary devices.

\textbf{For modern poetry}: Plan the tone, language, lineation,
semantic progression, and imagery.

Immediately after \texttt{</thinking>}, output only the final poem.
Both the analysis and poem must be produced in the same response.

\promptsectionhead{User Prompt:}
Compose a \promptplaceholder{poetic form} with the following specifications:
\begin{promptitemize}
  \item \textbf{Theme:} \promptplaceholder{theme}
  \item \textbf{Poetic form:} \promptplaceholder{poetic form}
  \item \textbf{Meter:} \promptplaceholder{meter}
  \item \textbf{Length:} exactly between
        \promptplaceholder{length low} and
        \promptplaceholder{length high} couplets
\end{promptitemize}

\begin{tcolorbox}[
  promptgreenblock,
  title={Form-Dependent Adaptation}
]
\begin{promptitemize}
  \item For a \textbf{rubai} or \textbf{dobayti},
        the poem must contain exactly two couplets;
        hemistichs 1, 2, and 4 rhyme,
        while rhyme in hemistich 3 is optional.

  \item For a \textbf{single-bayt poem},
        the output is exactly one couplet.

  \item For \textbf{modern poetry},
        no mandatory prosodic meter is imposed
        and the required length is specified in lines.
\end{promptitemize}
\end{tcolorbox}

Before producing the poem, plan step by step inside the
\texttt{<thinking>} section.

Using all supplied information and constraints, determine how the poem
will satisfy the requested form, meter, structure, number of couplets
or lines, theme, and other requirements while maintaining coherence,
fluency, imagery, and literary quality.

For classical forms, decide on the meter, rhyme pattern, refrain,
structural progression, semantic progression, and literary devices.

For modern poetry, plan the tone, diction, lineation,
semantic progression, and imagery.

The analysis must be written as forward-looking planning before
composition, not as a retrospective explanation of a poem
that has already been written.
\newline \newline

\textbf{Final Response Format:}

\ttfamily
<thinking>\\
\promptplaceholder{analysis and planning}\\
</thinking>\\
\promptplaceholder{final poem}
\newline \newline

After closing \texttt{</thinking>},
        immediately produce the final poem.
The poem must be new and original
        and must not rewrite an existing poem.
After \texttt{</thinking>},
        output only the poem;
        do not add a title, explanation, label, or JSON.
Write each hemistich on a separate line
        and place one blank line between consecutive couplets
        in couplet-based forms.

\end{tcolorbox}

\captionof{figure}{English translation of the single-call
chain-of-thought prompt template.}
\label{fig:prompt-cot}

\clearpage

\begin{tcolorbox}[promptframe]
{\Large\bfseries
Translated Prompt 5: Completion
}

\promptsectionhead{System Prompt:}

You are a highly skilled Persian poet. Based on the given poetic form,
theme, and specifications, compose an original and fresh poem.

The opening portion of the poem, consisting of the first couplet,
first hemistich, or first line, is provided;
compose its continuation.

\promptsectionhead{User Prompt:}

Compose a \promptplaceholder{poetic form} with the following specifications:

\begin{promptitemize}
  \item \textbf{Theme:} \promptplaceholder{theme}
  \item \textbf{Poetic form:} \promptplaceholder{poetic form}
  \item \textbf{Meter:} \promptplaceholder{meter}
  \item \textbf{Length:} exactly between
        \promptplaceholder{length low} and
        \promptplaceholder{length high} couplets
\end{promptitemize}

\begin{tcolorbox}[
  promptgreenblock,
  title={Form-Dependent Adaptation}
]
\begin{promptitemize}
  \item For a \textbf{rubai} or \textbf{dobayti},
        the required length is exactly two couplets.

  \item For a \textbf{single-bayt poem},
        both hemistichs must follow the specified meter exactly.

  \item For \textbf{modern poetry},
        the prosodic-meter section is omitted;
        only the form description, theme,
        and required line count are supplied.
\end{promptitemize}
\end{tcolorbox}

\promptsectionhead{ }

\textbf{Given Opening:}

\begin{tcolorbox}[
  promptgrayblock,
  title={Seed Text}
]
\ttfamily
\promptplaceholder{opening seed}
\end{tcolorbox}

\begin{tcolorbox}[
  promptgreenblock,
  title={Continuation Instructions}
]

\begin{promptitemize}
  \item For classical couplet-based forms,
        the given seed is the first couplet.

  \item For a single-bayt poem,
        the given seed is the first hemistich.

  \item For modern poetry,
        the given seed is the first line.
\end{promptitemize}

\end{tcolorbox}

Based on the given opening and the specifications above,
compose the remainder of the poem.
The poem must be new and original.

Output only the continuation of the poem.
Do not repeat the supplied opening seed.
Do not add an explanation, title,
        label, or extra formatting.

\end{tcolorbox}

\captionof{figure}{English translation of the completion prompt template.}
\label{fig:prompt-completion}

\clearpage

\begin{tcolorbox}[promptframe]
{\Large\bfseries
Translated Prompt 6: LLM-as-a-Judge Evaluation of Persian Poetry
}

\promptsectionhead{System Prompt:}

You are an evaluator of Persian poetry. You receive one poem and assign
scores to it according to six evaluation criteria.
\promptsectionhead{ }
\textbf{General Evaluation Rules}
\begin{promptitemize}
  \item Do not evaluate meter or rhyme. They are assessed separately and
        automatically. Do not penalize a poem because its meter is incorrect
        or its rhyme is flawed.

  \item The number of literary devices does not increase the score. A simple
        but vivid image may receive a high score, whereas a poem overloaded
        with forced literary devices may receive a low score.

  \item Length is not a measure of quality.

  \item Use the full scoring range from 1 to 5. Assign 1 when the poem is
        poor and 5 when it is good.
\end{promptitemize}

\promptsectionhead{ }
 Return only one valid JSON object.
 For every scored criterion, place \texttt{reason} before
        \texttt{score}.
Each \texttt{reason} must be brief and concise.

\promptsectionhead{User Prompt:}

Evaluate the following poem according to the scoring system below"

\begin{tcolorbox}[
  promptgrayblock,
  title={[0] Overall}
]

Judge the poem intuitively after reading it once. Do not analyze it.
Provide this score before all other criteria.

\begin{promptenumerate}
  \item It is not poetry at all; the words are merely placed
        beside one another.
  \item It is a poem, but a weak one; there is nothing worth
        rereading.
  \item Average; it is not bad, but it is forgettable.
  \item Good; it contains at least one memorable couplet or image.
  \item Brilliant; it can stand alongside good human-written poetry.
\end{promptenumerate}
\end{tcolorbox}

\begin{tcolorbox}[
  promptgrayblock,
  title={[1] Novelty}
]

Are the poem's images fresh or repetitive?

\textbf{Test:} Could the same image be found verbatim in another classical
ghazal?

\textbf{Common clich\'es:} face $\leftrightarrow$ moon,
stature $\leftrightarrow$ cypress, hair $\leftrightarrow$ snare,
lips $\leftrightarrow$ ruby, heart $\leftrightarrow$ fire,
candle $\leftrightarrow$ moth, eyes $\leftrightarrow$ narcissus,
and tears $\leftrightarrow$ sea.

\textbf{Included in this criterion:} repetitive or clich\'ed imagery; absence
of imagery and completely direct expression.

\textbf{Not included in this criterion:} the number of images; difficulty in
understanding an image.

\begin{promptenumerate}
  \item All images are clich\'ed.
  \item The same clich\'es appear with only superficial rearrangement.
  \item Most images are repetitive, but one part of the poem contains
        an unexpected connection.
  \item The poem contains several images that do not immediately
        come to mind.
  \item The imagery is fresh and unprecedented while remaining
        well motivated.
\end{promptenumerate}
\end{tcolorbox}

\begin{tcolorbox}[
  promptgrayblock,
  title={[2] Emotion}
]

Does the poem convey emotion, or does it merely name an emotion?

\textbf{Test:} If words such as ``love,'' ``sorrow,'' ``tears,'' ``pain,''
and ``burning'' are removed, does the emotional effect remain?

\textbf{Included in this criterion:} cold and lifeless imagery; claiming an
emotion without creating it.

\textbf{Not included in this criterion:} the intensity of individual words.
An accumulation of intense expressions such as ``sigh,'' ``I burned,'' and
``lament'' does not by itself indicate that emotion has been created.

\begin{promptenumerate}
  \item Completely emotionless.
  \item Emotion is only declared, not created.
  \item Part of the poem conveys emotion, while another part is
        merely decorative.
  \item The emotion is continuous and believable, and the images
        serve it.
  \item Emotion and imagery are inseparable.
\end{promptenumerate}
\end{tcolorbox}

\begin{tcolorbox}[
  promptgrayblock,
  title={[3] Cohesion}
]

Does the poem form a coherent whole, or is it merely a sequence of independent
couplets?

\textbf{Test:} If the positions of two couplets are exchanged, does anything
in the poem change?

\textbf{Included in this criterion:} unrelated couplets; contradictions among
couplets; stagnation and repetition of the same point.

\textbf{Not included in this criterion:} merely sharing a general theme is not
enough and should receive a low score.

\begin{promptenumerate}
  \item The couplets are unrelated or contradictory.
  \item They share only a general theme and have no lexical links.
  \item Some parts are connected, but the connection is not sustained
        throughout the poem.
  \item The vocabulary belongs to a related semantic world, and the
        images reinforce one another.
  \item The lexical links and structure are fully coherent and
        progressive.
\end{promptenumerate}

For a single-bayt poem, evaluate only the relationship between its two
hemistichs.
\end{tcolorbox}

\begin{tcolorbox}[
  promptgrayblock,
  title={[4] Naturalness}
]

Are the sentences well formed, and are the words used appropriately?

\textbf{Test:} Is each sentence complete? Can it be rewritten in simple prose?
Does it contain a redundant word? Has a word been used only to satisfy rhyme?

\textbf{Included in this criterion:} incomplete or verbless sentences; invented
or rhyme-driven wording; failure to understand the meaning when caused by
incorrect sentence structure.

\textbf{Not included in this criterion:} meter, rhyme, or simplicity of language.

\begin{promptenumerate}
  \item The sentence structure is broken or incomplete.
  \item The language is artificial or filled with redundant and
        rhyme-driven words.
  \item The language is correct and fluent, but entirely ordinary.
  \item The language is correct and carefully selected; it rises
        above everyday speech without becoming artificial.
  \item No word is redundant or replaceable.
\end{promptenumerate}
\end{tcolorbox}

\begin{tcolorbox}[
  promptgrayblock,
  title={[5] Music}
]

Evaluate the sound of the poem when read aloud, independently of meter and rhyme.

\textbf{Test:} Consider ease of pronunciation, pleasant repetition of sounds,
and internal musicality.

\textbf{Included in this criterion:} difficult pronunciation; unpleasant
collisions of sounds; irritating repetition of a word.

\textbf{Not included in this criterion:} meter, rhyme, or refrain.

\begin{promptenumerate}
  \item Difficult to read aloud.
  \item It can be read without difficulty, but it has no deliberate
        sound pattern.
  \item Occasionally musical.
  \item Effective internal music.
  \item Consistent internal music aligned with the poem's theme.
\end{promptenumerate}

For modern poetry, this is the only musical layer and should therefore receive
greater importance.
\end{tcolorbox}

\begin{tcolorbox}[
  promptgrayblock,
  title={[6] Clarity (No Score; choose one.)}
]

Select exactly one of the following labels:

\begin{promptitemize}
  \item \textbf{explicit:} Everything is stated directly; there is nothing to
        discover.
  \item \textbf{balanced:} The meaning becomes clear after brief reflection,
        and discovering it is enjoyable.
  \item \textbf{obscure:} The sentences are structurally correct, but the meaning
        cannot be recovered.
  \item \textbf{mixed:} Some parts are overly explicit, while others are obscure.
\end{promptitemize}

If the meaning is unclear because the sentence structure is incorrect, do not
select \texttt{obscure}. Instead, assign a low score under Criterion~[4].
\end{tcolorbox}
\promptsectionhead{ }
\textbf{Poem:}

\begin{tcolorbox}[
  promptgrayblock,
  title={Poem to Be Evaluated}
]
\ttfamily
\promptplaceholder{poem text}
\end{tcolorbox}

\end{tcolorbox}

\captionof{figure}{English translation of the LLM-as-Judge prompt template.}
\label{fig:prompt-llm-judge}

\clearpage

\end{document}